\documentclass[letterpaper]{article} 
\usepackage[preprint]{aaai2027} 

\usepackage[hyphens]{url} 
\usepackage{graphicx} 
\usepackage{natbib} 
\usepackage{caption} 
\usepackage{amsmath}
\usepackage{amssymb}
\usepackage{amsthm}
\usepackage{mathtools}

\usepackage{algorithm}
\usepackage{algorithmic}
\usepackage[capitalize]{cleveref}
\usepackage{complexity}

\usepackage{booktabs}
\usepackage{array}
\graphicspath{{figures/}}

\newtheorem{theorem}{Theorem}
\newtheorem{lemma}[theorem]{Lemma}
\newtheorem{proposition}[theorem]{Proposition}
\newtheorem{corollary}[theorem]{Corollary}

\theoremstyle{definition}
\newtheorem{definition}[theorem]{Definition}

\theoremstyle{remark}
\newtheorem{remark}[theorem]{Remark}

\newcommand{\FOMC}{\operatorname{\mathsf{FOMC}}}
\newcommand{\WFOMC}{\operatorname{\mathsf{WFOMC}}}
\newcommand{\WMC}{\operatorname{\mathsf{WMC}}}

\newcommand{\fastwfomc}{\textsc{FastWFOMC}}
\newcommand{\Preds}{\mathcal{P}}
\newcommand{\Cells}{\mathcal{C}}
\newcommand{\Nat}{\mathbb{N}}
\newcommand{\Real}{\mathbb{R}}

\newcommand{\fomodels}[2]{\mathcal{M}_{#1, #2}}

\newcommand{\world}{\omega}
\newcommand{\sentence}{\Psi}
\newcommand{\weight}{w}
\newcommand{\negweight}{\bar{w}}
\newcommand{\cellconfig}{\boldsymbol{\zeta}}
\newcommand{\ufotwo}{\ensuremath{\mathbf{UFO}^{2}}}
\newcommand{\fotwo}{\ensuremath{\mathbf{FO}^{2}}}
\newcommand{\ctwo}{\ensuremath{\mathbf{C}^{2}}}

\renewcommand{\BP}{\mathcal{B}}
\newcommand{\bpw}{\operatorname{bpw}}
\newcommand{\jbpw}{\operatorname{jbpw}}

\title{Scaling Exact Lifted Inference with Boundary Profile Decompositions}

\author{
  Fuhai Zheng\textsuperscript{\rm 1},
  Yuanhong Wang\textsuperscript{\rm 1}\thanks{Corresponding authors.},
  Yuyi Wang\textsuperscript{\rm 2},
  Ond\v{r}ej Ku\v{z}elka\textsuperscript{\rm 3}\footnotemark[1]
}
\affiliations{
  \textsuperscript{\rm 1}School of Artificial Intelligence, Jilin University\\
  \textsuperscript{\rm 2}CRRC Zhuzhou Institute \& Tengen Intelligence Institute\\
  \textsuperscript{\rm 3}Faculty of Electrical Engineering, Czech Technical University in Prague\\
  zhengfh26@mails.jlu.edu.cn, lucienwang@jlu.edu.cn, yuyiwang920@gmail.com, ondrej.kuzelka@fel.cvut.cz
}

\begin{document}

\maketitle
\begin{abstract}
Exact inference in statistical relational models is challenging because the number of possible worlds grows exponentially with the domain size. Lifted inference mitigates this problem by exploiting symmetries among objects and achieves polynomial-time complexity in the domain size for many theories. However, this theoretical guarantee often hides a large polynomial degree determined by the structure of the input theory, limiting practical scalability. We study this issue in weighted first-order model counting (WFOMC), a general framework for exact inference in statistical relational models. Existing cell-based WFOMC algorithms compile a theory into cells, each representing a possible logical type of a domain object, and compute over the possible distributions of objects among cells. We observe that during such computations, individual cell counts are not always necessary. For a subproblem, the individual counts of cells with identical interactions with the remaining cells can be replaced by a single aggregate count. We introduce boundary profiles and propose Boundary Profile Dynamic Programming (BP-DP), an exact inference algorithm that decomposes the cell interaction structure and retains only the information required across decomposition boundaries. For a given decomposition, BP-DP makes the domain-size exponent depend on the structural width of the decomposition rather than the total number of cells. We further show that finding an optimal decomposition is NP-hard and develop practical search strategies. Experiments on 28 benchmark families demonstrate that BP-DP substantially improves the scalability of exact lifted inference. Compared with FastWFOMC, BP-DP matches or exceeds the largest solved domain size on the tested grids in every benchmark family, exceeds it in 21 of 28, and achieves a $3.71\times$ geometric-mean speedup on the 192 jointly solved instances.
\end{abstract}


\section{Introduction}

Statistical relational learning combines first-order representations with probabilistic semantics to describe uncertain domains containing exchangeable objects~\citep{getoor2007introduction,richardson2006markov}.
These representations compactly describe families of ground probabilistic models, but exact inference can still require summing over a number of possible worlds that grows exponentially with the domain size.

Lifted inference reduces this cost by exploiting exchangeability among objects and symmetries in the model~\citep{poole2003first,milch2008lifted,taghipour2013lifted}.
Among the various approaches to lifted inference,
weighted first-order model counting (WFOMC) provides a general formulation
in which the models of a first-order sentence are assigned weights through their positive and negative ground atoms~\citep{vandenbroeckLiftedProbabilisticInference2011,Beame_2015}.
Existing work has established that WFOMC is polynomial in the domain size
for several expressive logical fragments~\citep{van2014skolemization,kuzelka2021weighted,toth2023lifted,toth2024complexity}.
However, this guarantee, known as \emph{domain liftability},
treats the input sentence and weighting scheme as fixed and therefore hides the degree of the resulting polynomial.

For the two-variable fragment of first-order logic (\fotwo{}),
a standard cell-based WFOMC computation proceeds in two steps.
First, it enumerates the valid \emph{cells},
each a complete truth assignment to the unary and reflexive binary atoms for a single domain element.
For example, in a smoking--friendship model,
suppose self-friendship is forbidden and a smoker's friends must also smoke.
The two valid cells are then $(\neg fr(x,x) \land sm(x))$ and $(\neg fr(x,x) \land \neg sm(x))$,
distinguishing smokers from non-smokers.
The computation then sums over \emph{cell configurations},
which record how many domain elements are allocated to each cell.
If the fixed sentence produces $p$ valid cells,
there are $\binom{n+p-1}{p-1}=O(n^{p-1})$ such configurations for a domain of size $n$, with $p$ fixed.
Although $p$ is treated as a constant in data-complexity analysis,
it depends on the input sentence and can be large in practice.
Consequently, a theory may be domain-liftable while its exact model count remains prohibitively expensive.

A complementary perspective is provided by combined complexity, in which the sentence is also part of the input.
\citet{Beame_2015} showed that the unweighted first-order model-counting problem is $\#\P$-complete already for \fotwo{} in this setting.
However, this general hardness result does not rule out efficient algorithms for inputs with additional structure.
The same distinction occurs in many combinatorial problems,
where although the unrestricted problem is hard,
instances with restricted structure, e.g., bounded treewidth, can admit substantially more efficient algorithms.

In this paper, we study such structure after a sentence has been compiled into cells and their pairwise interactions.
The computation has the standard form
\begin{equation}
\label{eq:intro-cell-count}
n!
\sum_{\cellconfig\in\Nat^p:|\cellconfig|=n}\;
\prod_{i=1}^{p}\phi_i(\zeta_i)
\prod_{1\leq i<j\leq p}r_{i,j}^{\zeta_i\zeta_j},
\end{equation}
where $\cellconfig=(\zeta_1,\ldots,\zeta_p)$ records the number of domain elements assigned to each cell.
The factor $\phi_i(\zeta_i)$ combines their local weights and within-cell pair interactions,
including the normalization $1/\zeta_i!$.
For two distinct domain elements in cells $i$ and $j$,
$r_{i,j}$ is the total weight of all allowed assignments to the binary relations between them.
Direct enumeration sums over every $\cellconfig$ and retains all individual cell counts.
Our main observation is that a partial computation often needs to expose much less information.

Consider a subset $X$ of cells.
A cell's \emph{boundary profile} is its vector of interaction coefficients with cells outside $X$.
We group cells $i,i'\in X$ when $r_{i,j}=r_{i',j}$ for each $j\notin X$; the shared value may depend on $j$.
For any fixed outside allocation, their cross-boundary interaction factor depends only on their total count.
The grouping depends on $X$.
Cells in a group may still have different local weights and internal interactions;
these contributions are summed exactly within the subproblem.
We prove that one aggregate count per group suffices for the remaining computation.

We organize these partial computations in a binary decomposition of the cells and evaluate them using dynamic programming.
The resulting method, Boundary Profile Dynamic Programming (BP-DP), retains only the boundary profile counts required at each stage of the decomposition.
Its domain-size exponent is determined not by the total number $p$ of cells, but by the largest number $q$ of profile counts that must be combined at one step, which we call the \emph{join boundary profile width}.
This distinction allows the number of cells to grow without increasing the exponent of the domain size.
For example, path-like interaction matrices with arbitrarily many cells admit decompositions with $q\leq 3$.
Given such a decomposition with precomputed structural data, evaluation takes $O(p n^3 \log(n+1))$ arithmetic operations.
More generally, BP-DP applies uniformly to any family in which the join boundary profile width remains bounded, even when the total number of cells is unbounded.

We evaluate BP-DP on $28$ benchmark families covering various types of theories.
The results show that BP-DP significantly improves the scalability of cell-based exact lifted inference.
Compared with \fastwfomc{}~\citep{van2021faster}, BP-DP matches or exceeds the largest solved domain size in every benchmark family, exceeds it in $21$ of $28$, and achieves a $3.71\times$ geometric-mean speedup on jointly solved instances.
This version includes the technical appendices.

\section{Preliminaries}
\label{sec:preliminaries}

In this section, we review the necessary background on weighted first-order model counting (WFOMC).
We use $\Nat=\{0,1,\ldots\}$, and for a finite index set $S$,
$\Nat^S$ denotes the set of nonnegative integer vectors indexed by $S$.
Bold lowercase symbols, such as $\mathbf{x}$ and $\boldsymbol{\alpha}$, denote vectors;
for $\mathbf{x}=(x_i)_{i\in S}\in\Nat^S$, we write $|\mathbf{x}|:=\|\mathbf{x}\|_1=\sum_{i\in S}x_i$,
whereas $|S|$ denotes the cardinality of a set.
For a positive integer $n$, let $[n]=\{1,\ldots,n\}$ denote the finite domain, which we assume to be nonempty.
We use $0^0=1$.

\subsection{Weighted First-Order Model Counting}

We consider function-free first-order logic over a finite relational vocabulary $\Preds$,
interpreted over the fixed domain $[n]$.
A possible world assigns a truth value to every ground atom over this domain.
A \emph{model} of a FOL sentence $\sentence$ is a possible world that satisfies $\sentence$.
We denote the set of its models over $[n]$ by $\fomodels{\sentence}{n}$.

Given $\sentence$ and $n$, \emph{first-order model counting (FOMC)} asks for $\FOMC(\sentence,n)=|\fomodels{\sentence}{n}|$.
\emph{Weighted first-order model counting (WFOMC)} generalizes FOMC by assigning a weight to each model and computing the sum of weights of all models.
Let $\weight,\negweight:\Preds\rightarrow\Real$ assign weights to positive and negative ground literals,
respectively, according to their predicate symbols.
For a finite consistent set $L$ of literals,
let $L_T$ and $L_F$ denote its positive and negative literals, respectively.
Its weight is defined as
\begin{equation*}
W(L;\weight,\negweight)
:=
\prod_{\ell\in L_T}
\weight\bigl(\operatorname{pred}(\ell)\bigr)
\cdot
\prod_{\ell\in L_F}
\negweight\bigl(\operatorname{pred}(\ell)\bigr),
\end{equation*}
where $\operatorname{pred}(\ell)$ is the predicate symbol of $\ell$.
A possible world is identified with the complete set of ground literals that it satisfies,
so this definition also gives $W(\world;\weight,\negweight)$.
We omit the weighting functions and write $W(L)$ when they are clear from context.
The weighted first-order model count is
\begin{equation*}
\WFOMC(\sentence,n,\weight,\negweight)
=
\sum_{\mu\in\fomodels{\sentence}{n}}
W(\mu;\weight,\negweight).
\end{equation*}

\subsection{Cell-Based Compilation}
\label{sec:cell-based-compilation}
\label{sec:cell-based-wfomcs}

We work with the \emph{universally quantified two-variable fragment} \ufotwo{},
whose sentences have the form $\sentence=\forall x\forall y\,\psi(x,y)$ with quantifier-free $\psi$.
WFOMC for \fotwo{} and \ctwo{} reduces to counting subproblems in this fragment
via WFOMC-preserving Skolemization~\citep{van2014skolemization}
and, for \ctwo{}, additional reductions using cardinality constraints and interpolation~\citep{kuzelka2021weighted,toth2024complexity}.

Domain liftability of \ufotwo{} was established through first-order knowledge compilation~\citep{broeckCompletenessFirstOrderKnowledge2011};
\citet{Beame_2015} gave a cell-based counting formulation.
We review this representation and the cell-graph compression of \citet{van2021faster} used for practical evaluation.

For the unary and binary vocabulary considered here,
a \emph{cell} is a complete truth assignment to its unary atoms $P(x)$ and reflexive binary atoms $R(x,x)$,
represented as a conjunction~\citep{van2021faster}.
A cell $C$ is \emph{valid} if $C(x)\models\psi(x,x)$,
meaning that its assignment satisfies the reflexive constraint.
For example, the sentence $\forall x \forall y: S(x,y) \lor R(y)$ has four candidate cells:
\begin{align*}
    S(x,x) &\land R(x), \quad S(x,x) \land \lnot R(x), \\
    \lnot S(x,x) &\land R(x), \quad \lnot S(x,x) \land \lnot R(x),
\end{align*}
Only the last is invalid, since it violates $S(x,x)\lor R(x)$.
Let $\Cells=\{C_1,\ldots,C_p\}$ be the valid cells, with $p=|\Cells|$.
We use $i\in[p]$ for cell indices and $a\in[n]$ for domain elements.
Viewing each cell as a set of literals gives its weight $W(C_i)$.
A \emph{cell configuration} is $\cellconfig\in\Nat^p$ with $|\cellconfig|=n$,
where $\zeta_i$ counts domain elements assigned to $C_i$.

Let $\psi^{\mathrm{ref}}(x,y)=\psi(x,y)\wedge\psi(y,x)$.
Over $[n]$, a \ufotwo{} sentence $\sentence = \forall x\forall y\,\psi(x,y)$ is equivalent to the following conjunction of ground instances:
\begin{equation}\label{eq:D}
  \begin{aligned}
    \sentence \equiv \left( \bigwedge_{a \in [n]} \psi(a,a) \right) \land \left( \bigwedge_{a,b \in [n]: a<b} \psi^{\mathrm{ref}}(a,b) \right).
  \end{aligned}
\end{equation}

An assignment $\tau\in[p]^n$ gives each domain element $a$ a cell index $\tau_a$.
With unary and reflexive literals fixed by $\tau$,
formulas for distinct unordered pairs have disjoint remaining atoms.
Let $\psi_{s,t}(x,y)$ be the resulting propositional formula over the non-reflexive atoms relating $x$ and $y$
when the cells of $x$ and $y$ are $C_s$ and $C_t$, respectively.
The \emph{pair interaction} between $C_s$ and $C_t$ is
\begin{equation*}
r_{s,t}
=
\WMC\bigl(\psi_{s,t}(a,b),\weight,\negweight\bigr).
\end{equation*}
Here $a\ne b$ but $s=t$ is allowed;
$\WMC$ sums satisfying-assignment weights over all binary atoms $P(a,b),P(b,a)$, including unconstrained ones.
By exchangeability of domain elements, this value is independent of the particular distinct elements $a$ and $b$.

Collecting the coefficients gives a symmetric interaction matrix $R=(r_{i,j})_{i,j\in[p]}\in\Real^{p\times p}$.
The WFOMC can be computed as:
\begin{equation}\label{eq:basicwfomc1}
  \begin{aligned}
    \sum_{\tau\in[p]^n} \ \prod_{a\in[n]} W(C_{\tau_a}) \prod_{a,b\in[n]:a<b} r_{\tau_a,\tau_b}.
  \end{aligned}
\end{equation}
The summand in \cref{eq:basicwfomc1} depends only on cell counts.
Grouping assignments by their configurations gives
\begin{equation}
\label{eq:cell-count-wfomc}
n!
\sum_{\substack{\cellconfig\in\Nat^p:\ |\cellconfig|=n}}\;
\prod_{i=1}^{p}
\frac{
W(C_i)^{\zeta_i}
r_{i,i}^{\binom{\zeta_i}{2}}
}{\zeta_i!}
\cdot
\prod_{1\leq i<j\leq p}
r_{i,j}^{\zeta_i\zeta_j}.
\end{equation}
The vector $\cellconfig$ is a histogram over cells;
$n!/\prod_i\zeta_i!$ counts the labeled assignments realizing each configuration,
as in lifted counting formulas~\citep{milch2008lifted,taghipour2013lifted}.
Subsequent computation uses only the compiled cell set $\Cells$, local weights $W(C_i)$,
and interaction matrix $R$.

\subsection{Existing Cell Compression}
\label{sec:existing-cell-compression}

\fastwfomc{}~\citep{van2021faster} accelerates the cell-based computation in Eq.~\eqref{eq:cell-count-wfomc}
using valid-cell filtering, simplifications for neutral interactions, and dynamic programming over the cell graph.
The \emph{cell graph} has one vertex per valid cell, labeled by $W(C_i)$ and $r_{i,i}$,
and edges labeled by $r_{i,j}$; edges of weight $1$ may be omitted.
The optimization most closely related to our method is \emph{symmetric-clique compression},
which replaces a collection of globally interchangeable cells by a single pseudo-cell.

A nonempty set $B\subseteq[p]$ is a symmetric clique if there are
$w_B,s_B,q_B$ and $(t_{B,k})_{k\notin B}$ such that
\[
\begin{aligned}
W(C_i)&=w_B,\quad r_{i,i}=s_B &&(i\in B),\\
r_{i,j}&=q_B &&(i,j\in B,\ i\ne j),\\
r_{i,k}&=t_{B,k} &&(i\in B,\ k\notin B).
\end{aligned}
\]
Thus its cells agree in local weights and self-interactions,
have uniform interactions between distinct members,
and interact identically with each outside cell.

Suppose that a total of \(m\) domain elements are assigned to the cells in \(B\).
Summing over all internal cell configurations gives
\[
J_B(m)
=
\sum_{\substack{\boldsymbol\zeta\in\Nat^B\\|\boldsymbol\zeta|=m}}
\frac{m!}{\prod_{i\in B}\zeta_i!}
\prod_{i\in B}
s_B^{\binom{\zeta_i}{2}}
\prod_{\substack{i,j\in B\\i<j}}
q_B^{\zeta_i\zeta_j}.
\]
The block can therefore be represented by a pseudo-cell whose count-dependent local contribution is $\frac{w_B^m J_B(m)}{m!}$.
Its interaction with an outside cell \(C_k\) depends only on the aggregate count \(m\), through the coefficient \(t_{B,k}\).
\fastwfomc{} computes $J_B(0),\ldots,J_B(n)$ by memoized dynamic programming
and evaluates the remaining expression on the resulting \emph{compressed cell graph}.

Our boundary profile aggregation introduced below generalizes and extends the idea of \fastwfomc{}
by considering equivalence relative to a decomposition boundary rather than global interchangeability.

\section{Boundary Profile Dynamic Programming}
\label{sec:bp-framework}

In this section, we introduce our \emph{Boundary Profile Dynamic Programming} (BP-DP) for WFOMC.
Throughout this section, we fix a domain size $n$ and a symmetric interaction matrix $R=(r_{i,j})_{i,j\in[p]}$ with cells $C_1,\ldots,C_p$.
If no valid cells exist, the count is zero for $n\geq1$; below assume $p\geq1$.

\subsection{Boundary Profiles}
\label{sec:bp-states}

Note that \cref{eq:cell-count-wfomc} contains a pair-interaction term for every pair of cells,
determined by the interaction matrix $R$.
For any nonempty block $X\subseteq[p]$, connected or not,
a subproblem over $X$ must therefore retain enough information to evaluate its interactions with $[p]\setminus X$.
Boundary profiles group the cells indexed by $X$ that have identical interactions with this complement.

\begin{definition}[Boundary profile]
For a nonempty block $X\subseteq[p]$ and $i\in X$,
the \emph{boundary profile} of the cell $C_i$ with respect to $X$ is
\[
\beta_X(i)
=
\bigl(r_{i,j}\bigr)_{j\in[p]\setminus X}.
\]
\end{definition}

Two indices $i,i'\in X$ are \emph{boundary equivalent}, written $i\equiv_X i'$, if $\beta_X(i)=\beta_X(i')$.
The equivalence classes partition the cell indices in $X$.
We denote this partition and its number of classes by $\BP_R(X)=X/{\equiv_X}$ and $d_R(X)=|\BP_R(X)|$ respectively.
Thus $r_{i,j}=r_{i',j}$ for each outside $j$; the common value can depend on $j$.

For a local configuration $\boldsymbol{k}=(k_i)_{i\in X}\in\Nat^X$, define its boundary aggregation by
\begin{equation*}
\eta_X(\boldsymbol{k})
:=
\left(
\sum_{i\in B}k_i
\right)_{B\in\BP_R(X)}.
\end{equation*}
We call $\mathbf c=\eta_X(\boldsymbol{k})$ the \emph{boundary state} induced by $\boldsymbol{k}$,
with $c_B=\sum_{i\in B}k_i$ for each class $B\subseteq X$.
It retains one aggregate count for each externally distinguishable class
rather than the individual count of every cell in $X$.

\begin{lemma}
\label[lemma]{lem:boundary-sufficiency}
Fix a nonempty block $X\subseteq[p]$ and an outside configuration $\boldsymbol{\ell}=(\ell_j)_{j\in[p]\setminus X}$.
For every local configuration $\boldsymbol{k}\in\Nat^X$,
the value of $\prod_{i\in X}\prod_{j\notin X}r_{i,j}^{k_i\ell_j}$ can be computed from the boundary state $\eta_X(\boldsymbol{k})$ alone,
without knowledge of the individual counts $k_i$.
\end{lemma}

\begin{proof}
By boundary equivalence, $r_{i,j}=r_{i',j}$ whenever $i\equiv_X i'$ and $j\notin X$.
Hence, for $B\in\BP_R(X)$ and $j\notin X$, the quantity
$r_{B,j}:=r_{i,j}$ is well-defined for any $i\in B$.
The cross-interaction factor satisfies
\[
\prod_{i\in X}\prod_{j\notin X}r_{i,j}^{k_i\ell_j}
=
\prod_{j\notin X}\prod_{B\in\BP_R(X)}
r_{B,j}^{c_B\ell_j},
\]
where $c_B=\sum_{i\in B}k_i$, leading to the desired expression in terms of the boundary state $\mathbf c=\eta_X(\boldsymbol{k})$.
\end{proof}

Thus, for every outside configuration, local configurations with the same boundary state have the same cross-interaction factor.
For example, if $X=\{1,2\}$ and $r_{1,j}=r_{2,j}$ for every $j\notin X$,
only $c=k_1+k_2$ is needed across the boundary.
The table still sums distinct local and internal contributions exactly.

\subsection{Boundary Profile Decomposition Trees}
\label{sec:bp-dp}

We organize the computation hierarchically using a decomposition tree over cells.
A \emph{boundary profile decomposition tree} is a rooted full binary tree $T$ whose leaves are bijectively labeled by $[p]$.
For each node $t$, let $X_t$ be the set of cell indices at the leaves of its subtree.
We write $\BP_t=\BP_R(X_t)$; the root block is $[p]$.

When moving from a child to its parent, boundary classes can merge but cannot split.
In fact, if $a$ is a child of $t$, then $[p]\setminus X_t\subseteq[p]\setminus X_a$, and hence
\begin{equation*}
i\equiv_{X_a}i'
\quad\Longrightarrow\quad
i\equiv_{X_t}i'
\qquad (\forall i,i'\in X_a).
\end{equation*}
Consequently, every class $A\in\BP_a$ is contained in a unique class of $\BP_t$.
Let $\pi_{a\to t}(A)$ denote this parent class.
A child-state coordinate $\alpha_A$ counts all domain elements assigned to cells in the class $A$,
not to a single cell.
The induced pushforward of a child state $\boldsymbol\alpha\in\Nat^{\BP_a}$ is defined by
\begin{equation*}
\bigl(\rho_{a\to t}(\boldsymbol\alpha)\bigr)_Q
=
\sum_{\substack{A\in\BP_a:\
                 \pi_{a\to t}(A)=Q}}
\alpha_A,
\qquad Q\in\BP_t.
\end{equation*}
Thus, $\rho_{a\to t}$ adds the counts of all child classes that merge into the same parent class.

\subsection{Boundary Profile Dynamic Programming}

We now present BP-DP for a given boundary profile decomposition tree $T$.

\paragraph{Dynamic-programming tables.}

For $i\in[p]$ and $k\in\{0,\ldots,n\}$, define the normalized local factor
\begin{equation}
\label{eq:normalized-local-factor}
\phi_i(k)
:=
\frac{W(C_i)^k r_{i,i}^{\binom{k}{2}}}{k!}.
\end{equation}
This factor absorbs the contribution local to cell $C_i$ together with the denominator $k!$ from the multinomial coefficient,
leaving the global factor $n!$ to be restored at the root.

For a node $t$, define the state space
\[
\mathcal S_t
=
\left\{
\mathbf c\in\Nat^{\BP_t}:
|\mathbf c|\leq n
\right\},
\]
where $|\mathbf c|$ is the total element count represented by the boundary state.

Define the table $F_t:\mathcal S_t\to\Real$ by the invariant
\begin{equation}
\label{eq:bp-table-invariant}
\begin{aligned}
F_t(\mathbf c)
={}&
\sum_{\substack{\boldsymbol{k}\in\Nat^{X_t}:\\
                 \eta_{X_t}(\boldsymbol{k})=\mathbf c}}
\prod_{i\in X_t}\phi_i(k_i)
\prod_{\substack{i,j\in X_t\\i<j}}
r_{i,j}^{k_i k_j}.
\end{aligned}
\end{equation}
Thus, $F_t(\mathbf c)$ sums the contributions of all local configurations on $X_t$ that induce the same boundary state $\mathbf c$.
It contains every local factor and pair interaction internal to $X_t$,
but no interaction between $X_t$ and its complement.

\paragraph{Join recurrence.}
Let $t$ be an internal node with children $a$ and $b$.
For $A\in\BP_a$ and $B\in\BP_b$, define $r_{A,B}=r_{i,j}$ for any $i\in A$ and $j\in B$.
This is well-defined, since membership in $A$ makes $r_{i,j}$ independent of $i$,
membership in $B$ makes $r_{j,i}$ independent of $j$, and symmetry gives $r_{j,i}=r_{i,j}$.

For child states $\boldsymbol\alpha\in\mathcal S_a$ and $\boldsymbol\gamma\in\mathcal S_b$,
define the cross-interaction kernel
\begin{equation*}
\Lambda_t(\boldsymbol\alpha,\boldsymbol\gamma)
=
\prod_{A\in\BP_a}\prod_{B\in\BP_b}
r_{A,B}^{\alpha_A\gamma_B}.
\end{equation*}
Then, we have the following recurrence for the join of two child tables.

\begin{proposition}
\label[proposition]{thm:bp-join-recurrence}
For every $\mathbf c\in\mathcal S_t$,
\begin{equation*}
\begin{aligned}
F_t(\mathbf c)
={}&
\sum_{\substack{
\boldsymbol\alpha\in\mathcal S_a,
\boldsymbol\gamma\in\mathcal S_b:\\
\rho_{a\to t}(\boldsymbol\alpha)
+\rho_{b\to t}(\boldsymbol\gamma)=\mathbf c}}
F_a(\boldsymbol\alpha)F_b(\boldsymbol\gamma)
\Lambda_t(\boldsymbol\alpha,\boldsymbol\gamma).
\end{aligned}
\end{equation*}
\end{proposition}

\begin{proof}
A configuration on $X_t$ restricts uniquely to the two child blocks.
If its child states are $\boldsymbol\alpha$ and $\boldsymbol\gamma$, boundary equivalence gives the cross term
$\prod_{i\in X_a,\,j\in X_b}r_{i,j}^{k_i k_j}
=\prod_{A\in\BP_a,B\in\BP_b}r_{A,B}^{\alpha_A\gamma_B}
=\Lambda_t(\boldsymbol\alpha,\boldsymbol\gamma)$.
The pushforwards give the parent state, and grouping configurations by their child states yields the recurrence.
\end{proof}

\paragraph{Root recovery.}
At the root, every index has the same empty boundary profile,
so $\BP_r=\{[p]\}$ and the required state is the one-dimensional vector $(n)$.
Restoring the factor $n!$ omitted by the normalized local factors gives
\begin{equation}
\label{eq:bp-root-recovery}
\WFOMC(\sentence,n,\weight,\negweight)
=
n!F_r((n)).
\end{equation}

Algorithm~\ref{alg:bp-dp} summarizes the bottom-up computation for a given decomposition tree.
All boundary partitions, child-to-parent maps,
and cross-class coefficients depend only on $R$ and $T$
and can be constructed before the numerical dynamic program begins.
The correctness of the algorithm follows from the recurrence and the root recovery described above.

\subsection{Complexity Analysis}
\label{sec:correctness-complexity}

\begin{algorithm}[t]
\caption{Boundary Profile Dynamic Programming}
\label{alg:bp-dp}
\begin{algorithmic}[1]
\REQUIRE Domain size $n$, interaction matrix $R$, cell weights $(W(C_i))_{i\in[p]}$, and decomposition tree $T$
\STATE Compute $\phi_i(k)$ from~\eqref{eq:normalized-local-factor} for all $i\in[p]$ and $k=0,\ldots,n$
\STATE Construct $\BP_t$, $\rho_{a\to t}$, and $r_{A,B}$ for all applicable nodes and classes
\FOR{each node $t$ in postorder}
    \IF{$t$ is a leaf labeled by $i$}
        \STATE Set $F_t((k))\gets\phi_i(k)$ for $k=0,\ldots,n$
    \ELSE
        \STATE Let $a,b$ be the children of $t$
        \STATE Set $F_t(\mathbf c)\gets 0$ for every $\mathbf c\in\mathcal S_t$
        \FOR{each $(\boldsymbol\alpha,\boldsymbol\gamma)\in\mathcal S_a\times\mathcal S_b$ with $|\boldsymbol\alpha|+|\boldsymbol\gamma|\leq n$}
            \STATE $\mathbf c\gets\rho_{a\to t}(\boldsymbol\alpha)+\rho_{b\to t}(\boldsymbol\gamma)$
            \STATE $F_t(\mathbf c)\gets F_t(\mathbf c)+F_a(\boldsymbol\alpha)F_b(\boldsymbol\gamma)\Lambda_t(\boldsymbol\alpha,\boldsymbol\gamma)$
        \ENDFOR
    \ENDIF
\ENDFOR
\RETURN $n!F_r((n))$
\end{algorithmic}
\end{algorithm}

We next analyze the arithmetic complexity of Algorithm~\ref{alg:bp-dp} in terms of the boundary profile widths of the decomposition tree.
\begin{definition}[Boundary profile width and join boundary profile width]
Let $T$ be a decomposition tree with interaction matrix $R$.
For each node $t\in V(T)$, let $d_t=|\BP_t|$ be the number of boundary profile classes at $t$.
The \emph{boundary profile width} (BP-width) of $T$ is
\[
\bpw(T,R)=\max_{t\in V(T)} d_t.
\]
The \emph{join boundary profile width} of $T$ is
\[
\jbpw(T,R)=\max_{t\in V_{\text{internal}}(T)} \bigl(d_{a(t)}+d_{b(t)}\bigr),
\]
where $a(t),b(t)$ are the children of internal node $t$.
For a single leaf ($p=1$), set $\jbpw(T,R)=0$; root recovery then uses its leaf table directly.
\end{definition}

\begin{theorem}
\label{thm:complexity}
Assume $p\geq2$, and suppose that the boundary partitions, class maps,
and cross-class coefficients of $T$ have been constructed.
Let $d=\bpw(T,R)$ and $q=\jbpw(T,R)$.
The following bounds are in $n$ for a fixed compiled representation and tree (hence fixed widths).
Algorithm~\ref{alg:bp-dp} uses $O\bigl(p d^2 n^q\log(n+1)\bigr)$ arithmetic operations and $O(pn^d)$ table entries.
\end{theorem}

\begin{proof}
A table with $d_t$ coordinates has $\binom{n+d_t}{d_t}$ states.
A join has $\binom{n+d_a+d_b}{d_a+d_b}=O(n^{d_a+d_b})$ feasible child-state pairs for fixed widths,
hence at most $O(n^q)$.
Each kernel has at most $d^2$ powers with exponents at most $n^2$,
so repeated squaring costs $O(d^2\log(n+1))$ operations per pair; pushforward and table-update costs are dominated.
Summing over the $p-1$ internal nodes gives the time bound,
and summing the state counts over all $2p-1$ nodes gives the space bound.
Precomputing the $pn$ local factors and $n!$ costs $O(pn\log(n+1))$,
also dominated because $p\geq2$ implies $q\geq2$.
\end{proof}

We remark that this is an arithmetic-operation bound;
exact bit complexity additionally depends on intermediate bit lengths.

\section{Searching Optimal Decomposition Trees}
\label{sec:decomposition-selection}

In this section, we study the problem of finding an optimal boundary profile decomposition tree when the interaction matrix $R$ is part of the input;
this is distinct from the data complexity of WFOMC for any fixed sentence.
We focus on the join boundary profile width as the optimization criterion,
as it controls the domain-size exponent in the arithmetic-operation bound for BP-DP.

We first prove that \textsc{JBP-Width}, the corresponding decision problem, is NP-complete.

\begin{definition}[\textsc{JBP-Width} Decision Problem]
Given a symmetric rational matrix $R$ and a nonnegative integer $k$,
decide whether some boundary profile decomposition tree $T$ satisfies $\jbpw(T,R)\leq k$.
\end{definition}

\begin{theorem}
\label{thm:jbp-width-np-complete}
\textsc{JBP-Width} is NP-complete,
even for symmetric matrices with diagonal entries $1$ and off-diagonal entries in $\{1,2\}$.
\end{theorem}

\begin{proof}[Proof sketch]
A candidate decomposition tree has polynomial size,
and its JBP-width can be computed in polynomial time by comparing the restricted rows of $R$ at every node,
so \textsc{JBP-Width} belongs to NP.

For NP-hardness, we reduce from \textsc{Pathwidth} on cobipartite graphs~\citep{fellows2009clique}.
The construction maps an instance $(G,k)$ to a graph $H$ and an integer $K$.
It proves that $\operatorname{pw}(G)\leq k$ exactly when $H$ has a decomposition tree
whose two child blocks expose a total of at most $K$ external-neighborhood classes at every join.
The equivalence follows from clique-width and linear clique-width bounds for clique blow-ups and bridge graphs.
The clique blow-up amplifies unit pathwidth gaps beyond the additive slack in the combined bridge-graph bounds,
enabling a separating threshold.
Encode $H$ by the symmetric matrix $R_H$ whose diagonal entries are $1$
and whose off-diagonal entries are $2$ for edges and $1$ for nonedges.
Two vertices have equal restricted rows in $R_H$ exactly when they have equal neighborhoods outside the corresponding block.
The external-neighborhood classes of $H$ are therefore precisely the boundary profile classes of $R_H$,
so the same decomposition trees have join boundary profile width at most $K$.
This gives the required polynomial-time reduction under the stated matrix restrictions.
\end{proof}

\cref{thm:jbp-width-np-complete} immediately implies that the problem of searching for an optimal decomposition tree is NP-hard.

The hardness result motivates heuristic search rather than unrestricted enumeration over decomposition trees.
Given $R$, the basic planner constructs three complementary heuristic candidates with single-cell leaves:
\begin{itemize}
\item The \emph{tail-caterpillar constructor} builds a cell ordering using two-step lookahead to keep the boundary widths of the growing prefix small,
and converts this ordering into a left-associated caterpillar.
\item The \emph{greedy-agglomerative constructor} starts from singleton leaves
and repeatedly joins the pair whose resulting partial tree has the smallest search key,
allowing it to form non-caterpillar subtrees.
\item The \emph{component-guided constructor} connects cells whose interaction is non-unit,
constructs a subtree inside each connected component, and joins the component subtrees only afterward.
\end{itemize}
When $p\leq12$, the planner also constructs an \emph{exact subset-DP candidate}.
It uses subset dynamic programming to retain one partial tree for every nonempty cell subset,
evaluates all unordered bipartitions, and returns a tree with minimum JBP-width among trees with single-cell leaves.
The exact constructor evaluates $O(3^p)$ candidate joins and stores $O(2^p)$ partial trees,
which motivates the threshold $p\leq12$.
The planner minimizes JBP-width over generated candidates; the heuristics have no approximation guarantee.

\section{Relation to Existing Lifted Inference Approaches}
\label{sec:relation-existing-approaches}

In this section, we discuss the relation as well as the distinctions
between BP-DP and existing lifted inference approaches.

\paragraph{\fastwfomc{}.}
\fastwfomc{}~\citep{van2021faster} combines valid-cell filtering with algebraic simplifications for neutral interactions and symmetric cliques.
Symmetric-clique compression requires equal local weights and self-interactions,
uniform interactions between distinct members, and identical interactions with each outside cell.
Boundary equivalence is instead node-relative: it equates only interactions across the current cut, while heterogeneous local weights and internal interactions are summed exactly in the child table.

\paragraph{Lifted variable elimination and FO-dtrees.}
Lifted variable elimination (LVE) represents repeated ground factors by parfactors and applies lifted multiplication, counting conversion, and sum-out to interchangeable parameterized random variables~\citep{taghipour2013lifted}.
FO-dtrees recursively organize these operations and characterize the resulting computation by lifted width~\citep{taghipour2013fodtrees}.
BP-DP shares this tree-and-interface view but, after cell compilation, uses cells rather than parfactors as leaves.
At a node \(t\), \(F_t\) sums contributions of cell configurations in \(X_t\) while retaining only boundary profile counts.
Its join is a specialized sum-product step that multiplies the child tables, inserts the exact cross-interaction kernel, and projects to the parent interface.
It is therefore not an LVE schedule over the original parameterized random variables.

\paragraph{Lifted junction trees.}
The lifted junction tree algorithm constructs a first-order junction tree (FO jtree) of parclusters over parameterized random variables, with separator messages computed using LVE~\citep{braun2016liftedjunction}.
By \cref{lem:boundary-sufficiency}, a BP-DP table has an analogous message interpretation: boundary profile counts form a sufficient interface state.
The analogy is structural: BP-DP performs one upward cell-count pass and has no running-intersection condition over the original variables.
FO jtrees amortize inference over queries or changing evidence for a fixed model;
both FO jtrees and BP-DP can reuse topology across domain sizes for fixed structure.

\section{Experiments}
\label{sec:experiments}

\begin{figure*}[t]
  \centering
  \includegraphics[width=\textwidth]{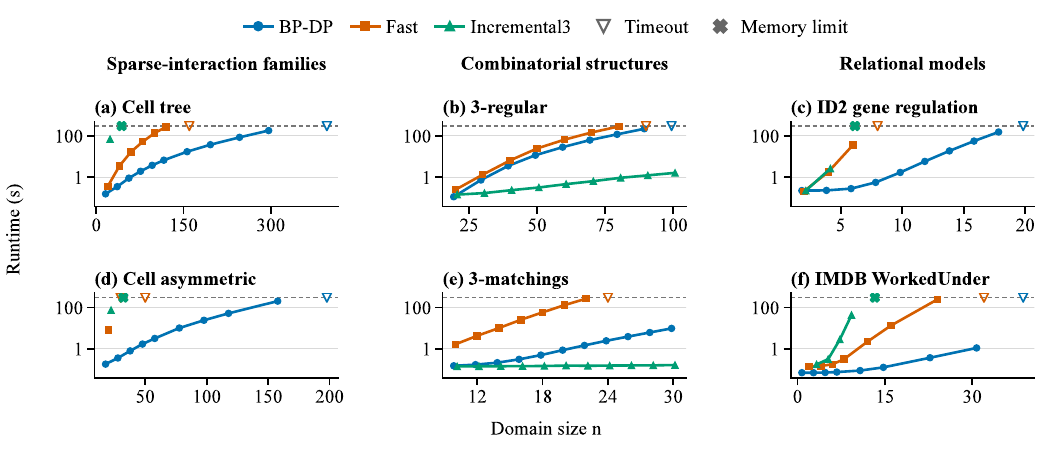}
  \caption{Representative runtime scaling for the three benchmark classes:
  sparse-interaction families, combinatorial structures, and relational models.
  Points are medians of three cold runs; downward triangles and crosses at
  300 seconds denote timeout and memory limit.}
  \label{fig:representative-scaling}
\end{figure*}

We compare BP-DP with \fastwfomc{}~\citep{van2021faster} and \textsc{Incremental3}~\citep{sun_fast_2026} across $28$ benchmark families grouped into three categories: sparse-interaction structures, combinatorial structures, and relational models.

\paragraph{Protocol.}
We use the implementation\footnote{\url{https://github.com/yuanhong-wang/WFOMC}} provided by \citet{sun_fast_2026} as the common experimental codebase and implement BP-DP within it.
For benchmarks originally specified in \ctwo{},
BP-DP and \fastwfomc{} operate on their \ufotwo{} reductions following \citet{toth2024complexity}, whereas \textsc{Incremental3} evaluates the original \ctwo{} inputs as intended by its design.
For each method--instance pair in the main comparison,
we perform three cold runs and report the median cold solver runtime only when all three runs succeed;
the reported BP-DP time includes compilation, decomposition search, and evaluation.
We impose a 300-second timeout and a 4\,GiB RSS limit on one Intel Xeon Gold 5218 core.

\paragraph{Sparse-interaction families.}
To isolate the structure used by BP-DP, we construct four eight-cell sentences.
Each sentence uses eight unary cell indicators, exactly one of which holds for each domain element; $E/2$ is symmetric and irreflexive, and its cell interaction graph is a path, tree, cycle, or asymmetric graph.  
Figure~\ref{fig:representative-scaling}(a,d) shows two representatives.
On the tree, the largest domain sizes solved on the tested grid are $300$ for BP-DP,
$120$ for \fastwfomc{}, and $20$ for \textsc{Incremental3}.
BP-DP is $16.0\times$ faster than \fastwfomc{} geometrically over their six jointly solved domains.
On the asymmetric graph the largest solved domain sizes are $160/20/20$, respectively.
The $n=40$ ablation in Table~\ref{tab:search-ablation} shows that the heuristic portfolio matches exact search's JBP-width on all four graphs.
For complete cold solves, heuristic/exact runtime ratios range from $0.92$ to $1.19$,
whereas forced greedy selection can be $328\times$ slower.

\begin{table}[tb]
  \centering
  \begin{tabular}{lcr}
    \toprule
    Interaction & \(q_{\mathrm H}/q_{\mathrm E}\) & \(t_{\mathrm G}/t_{\mathrm H}\) \\
    \midrule
    Path       & \(3/3\) & 3.81 \\
    Tree       & \(3/3\) & 15.72 \\
    Cycle      & \(4/4\) & 13.05 \\
    Asymmetric & \(4/4\) & 327.91 \\
    \bottomrule
  \end{tabular}
  \caption{Ablation of boundary profile searches at \(n=40\).  H, E, and G are the
  heuristic portfolio, exact subset search, and forced greedy search; \(q\)
  is join BP-width.}
  \label{tab:search-ablation}
\end{table}

\paragraph{Combinatorial structures.}
Across the $19$ combinatorial families drawn from the \fastwfomc{} and \textsc{Incremental3} benchmark suites, BP-DP solves at least the same maximum domain size as \fastwfomc{} in every family and a larger one in $13$, while achieving a lower paired geometric-mean runtime in $17$ families.
Figure~\ref{fig:representative-scaling}(b,e) illustrates two representative cases. 
On 3-regular graphs, BP-DP reaches $n=90$, compared with $80$ for \fastwfomc{}, and achieves a $2.13\times$ paired geometric-mean speedup. 
On three edge-disjoint perfect matchings, it reaches $n=30$, compared with $22$, with a $61.3\times$ speedup. 
\textsc{Incremental3} is faster on these two families and on several other families involving counting quantifiers. 
For such \ctwo{} benchmarks, the comparison reflects both algorithmic and representational differences: \textsc{Incremental3} evaluates the original \ctwo{} theory, whereas BP-DP operates on its \ufotwo{} reduction. 
These results show that BP-DP substantially strengthens cell-based inference, while methods based on alternative representations remain preferable in some regimes.

\paragraph{Relational models.}
The ID2 and IMDB WorkedUnder benchmarks are adapted \citep{brouard2013learning,mihalkova2007mapping}.
Their weighted clauses induce non-uniform local cell weights, which boundary profile aggregation allows.
BP-DP reaches domain sizes $18$ and $32$, versus $6/24$ for \fastwfomc{} and $4/8$ for \textsc{Incremental3}; the paired \fastwfomc{}/BP-DP ratios are $9.74\times$ and $13.4\times$.
We also evaluate Friends--Smokers, Academic Advising, and WebKB.
Across all four MLNs, BP-DP reaches farther than both baselines, with paired \fastwfomc{}/BP-DP ratios from $9.06\times$ to $13.4\times$.

\paragraph{Summary.}
Across $28$ benchmark families and $336$ domain-size instances, under the criterion that all three repetitions of a method--instance pair must succeed, BP-DP solves $271$ instances, compared with $192$ for \fastwfomc{} and $199$ for \textsc{Incremental3}. 
Relative to \fastwfomc{}, BP-DP matches or exceeds the largest solved domain size in every family and exceeds it in $21$ of $28$, while achieving a lower paired geometric-mean runtime in $26$ families. 
On the $192$ instances solved by both methods, BP-DP is faster on $175$ and achieves a $3.71\times$ geometric-mean speedup. 
The comparison with \textsc{Incremental3} is more balanced: each method is faster on $95$ jointly solved instances,
and their paired geometric-mean runtimes differ by only $1.14\times$, indicating complementary strengths. 
Among the $159$ instances solved by all three methods, BP-DP is fastest on $82$, \textsc{Incremental3} on $74$, and \fastwfomc{} on $3$. 
For \ctwo{} families, this comparison also reflects a difference in representation, since \textsc{Incremental3} evaluates the original \ctwo{} sentence, whereas BP-DP and \fastwfomc{} evaluate its reduction to \ufotwo{}.

\FloatBarrier
\section{Conclusion}
Domain liftability establishes polynomial-time exact inference in the domain size, but does not guarantee that the resulting polynomial is practically manageable.
This work shows that a key missing factor is the interaction structure exposed during computation.
By aggregating cells according to their boundary profiles, BP-DP makes the domain-size exponent depend on a decomposition width rather than the total number of cells.
Given a decomposition and precomputed structural data, this enables low-degree arithmetic evaluation even for families with an unbounded number of cells.
Our hardness result clarifies the challenge of discovering such decompositions, while the proposed search procedures make this structural advantage practical.
Experiments across $28$ benchmark families show that BP-DP consistently strengthens cell-based WFOMC and remains competitive with approaches based on alternative representations.
More broadly, our results establish boundary-aware decomposition as a principled route from theoretical domain liftability to practical scalability.

\section*{Acknowledgments}
Fuhai Zheng and Yuanhong Wang were supported by the National Natural Science Foundation of China (No.~62506141).
Yuyi Wang was supported by the Science and Technology Innovation Program of Hunan Province (No.2026RC1078).
Ond\v{r}ej Ku\v{z}elka was supported by the Czech Science Foundation project 23-07299S (``Statistical Relational Learning in Dynamic Domains'').

\bibliography{references}

\clearpage
\appendix
\numberwithin{equation}{section}
\numberwithin{theorem}{section}
\numberwithin{algorithm}{section}
\numberwithin{figure}{section}
\numberwithin{table}{section}

\section{Full Proof of the Hardness of \textsc{JBP-Width}}
\label{sec:supp-jbp-width}

This appendix provides the full proof of the \textsc{JBP-Width} theorem stated below.
The proof uses one auxiliary graph parameter, two connection lemmas proved here,
and the bridge and blow-up constructions of \citet{fellows2009clique}.
Throughout this section, graphs are finite, undirected, simple, and nonempty.
All rational matrix entries are represented exactly as binary numerator--denominator pairs,
and all integers use binary encoding.

\subsection{Boundary Profiles and the Auxiliary Graph Parameter}

We first restate the matrix parameter using the notation of the main paper.
Let $R=(r_{i,j})_{i,j\in[p]}$ be a symmetric matrix and let $\varnothing\neq X\subseteq[p]$.
For $i\in X$, recall that
\[
\begin{aligned}
\beta_X(i)&=\bigl(r_{i,j}\bigr)_{j\in[p]\setminus X},\\
\BP_R(X)&=X/{\equiv_X},\\
d_R(X)&=|\BP_R(X)|,
\end{aligned}
\]
where $i\equiv_X i'$ if and only if $\beta_X(i)=\beta_X(i')$.
If $T$ is a rooted full binary tree whose leaves are in bijection with $[p]$,
then $X_t$ denotes the leaf set below node $t$, and $a(t),b(t)$ denote the children of an internal node $t$.
For $p\geq2$, define
\[
\jbpw(T,R)
=
\max_{t\in V_\text{internal}(T)}
\bigl(d_R(X_{a(t)})+d_R(X_{b(t)})\bigr),
\]
and set $\jbpw(T,R)=0$ when $p=1$.
For convenience, write
\[
\jbpw(R)=\min_T\jbpw(T,R),
\]
where the minimum is over all such decomposition trees.
The decision problem \textsc{JBP-Width} takes an explicitly represented symmetric rational matrix $R$ and a nonnegative integer $k$,
and asks whether $\jbpw(R)\leq k$.

We now define the graph analogue used only in this proof.
For a graph $G=(V,E)$ and a nonempty set $X\subseteq V$, define an equivalence relation on $X$ by
\begin{equation*}
u\equiv_X^G v
\quad\Longleftrightarrow\quad
N_G(u)\cap(V\setminus X)
=
N_G(v)\cap(V\setminus X),
\end{equation*}
and let
\[
\mu_G(X)=\left|X/{\equiv_X^G}\right|.
\]
For a rooted full binary decomposition tree $T$ with leaf set $V$, define
\begin{align}
\operatorname{jmw}(T,G)
&=
\max_{t\in V_\text{internal}(T)}
\bigl(\mu_G(X_{a(t)})+\mu_G(X_{b(t)})\bigr),
\label{eq:supp-jmw-tree}\\
\operatorname{jmw}(G)
&=
\min_T\operatorname{jmw}(T,G). \notag
\end{align}
For a one-vertex graph, the maximum in Equation~\eqref{eq:supp-jmw-tree} is empty and we set $\operatorname{jmw}(T,G)=0$.
The name join module-width is only an auxiliary name for this proof;
we do not treat it as a previously established graph parameter.

The following encoding transfers this graph parameter exactly to the boundary profile parameter.

\begin{lemma}[Graph--matrix correspondence]
\label[lemma]{lem:supp-graph-matrix}
Let $G=(V,E)$ be a graph and define the symmetric matrix $R_G$, indexed by $V$, by
\[
(R_G)_{u,v}
=
\begin{cases}
2,&u\neq v\text{ and }uv\in E,\\
1,&\text{otherwise}.
\end{cases}
\]
Then, for every nonempty $X\subseteq V$,
\[
d_{R_G}(X)=\mu_G(X).
\]
Consequently, for every decomposition tree $T$ on $V$,
\[
\jbpw(T,R_G)=\operatorname{jmw}(T,G),
\]
and hence $\jbpw(R_G)=\operatorname{jmw}(G)$.
\end{lemma}

\begin{proof}
Fix $X\neq\varnothing$ and $u,v\in X$.
For every $z\in V\setminus X$, the entry $(R_G)_{u,z}$ equals $2$ exactly when $uz\in E$ and equals $1$ otherwise.
Therefore
\[
\bigl((R_G)_{u,z}\bigr)_{z\in V\setminus X}
=
\bigl((R_G)_{v,z}\bigr)_{z\in V\setminus X}
\]
if and only if
\[
N_G(u)\cap(V\setminus X)
=
N_G(v)\cap(V\setminus X).
\]
Thus the two equivalence relations induce the same partition of $X$, proving $d_{R_G}(X)=\mu_G(X)$.
Applying this equality to the two child sets at every internal node proves the equality for a fixed tree.
Taking the minimum over the same collection of leaf-labeled rooted full binary trees proves the final equality.
\end{proof}

\subsection{Connection with Clique-Width}
\label{sec:supp-connection-lemmas}

We use the standard clique-width operations:
creation of a labeled vertex, disjoint union, insertion of all edges between two distinct labels,
and uniform relabeling.
The clique-width $\operatorname{cw}(G)$ is the minimum number of labels required by such an expression.
A clique-width expression is linear if every disjoint-union operation has an initial one-vertex graph as one operand;
the corresponding minimum is the linear clique-width $\operatorname{lcw}(G)$.

The first connection lemma converts any fixed JMW decomposition into a clique-width expression
without losing a factor of two.

\begin{lemma}
\label[lemma]{lem:supp-cw-at-most-jmw}
For every graph $G$ with $|V(G)|\geq2$ and every decomposition tree $T$ of $G$,
\[
\operatorname{cw}(G)
\leq
\operatorname{jmw}(T,G).
\]
Consequently,
\[
\operatorname{cw}(G)
\leq
\operatorname{jmw}(G).
\]
\end{lemma}

\begin{proof}
Fix $T$ and put $q=\operatorname{jmw}(T,G)$.
For each node $t$, let
\[
\mathcal C_t=X_t/{\equiv_{X_t}^G}
\]
be its set of external-neighborhood classes.
Every nonroot node is a child of an internal node, and hence $|\mathcal C_t|\leq q$.
At the root, $V\setminus X_t=\varnothing$, so $|\mathcal C_t|=1$.
Since $|V(G)|\geq2$, the tree contains an internal node and each of its two nonempty child sets has at least one class;
therefore $q\geq2$.
It follows that $|\mathcal C_t|\leq q$ for every node.

We prove the following stronger statement by induction on the subtree rooted at $t$:

\emph{For every injection $\lambda_t:\mathcal C_t\to[q]$, there is a clique-width expression using at most $q$ labels that constructs $G[X_t]$ and leaves every vertex in a class $Q\in\mathcal C_t$ with label $\lambda_t(Q)$.}

If $t$ is a leaf, then $X_t=\{v\}$ and $\mathcal C_t$ has one class.
Creating $v$ with the label assigned by $\lambda_t$ proves the base case.

Suppose now that $t$ has children $a$ and $b$.
Write $d_a=|\mathcal C_a|$ and $d_b=|\mathcal C_b|$.
By the definition of $q$,
\begin{equation}
\label{eq:supp-child-class-budget}
d_a+d_b\leq q.
\end{equation}
When a child block is replaced by its parent block, the complement only becomes smaller.
Deleting comparison coordinates can merge external-neighborhood classes but cannot split one.
Hence each class in $\mathcal C_a\cup\mathcal C_b$ is contained in a unique class of $\mathcal C_t$.

For each parent class $Q\in\mathcal C_t$,
choose one child class contained in $Q$ as its representative and assign that representative the label $\lambda_t(Q)$.
There are $d_a+d_b-|\mathcal C_t|$ nonrepresentative child classes.
Equation~\eqref{eq:supp-child-class-budget} implies
\[
d_a+d_b-|\mathcal C_t|
\leq
q-|\mathcal C_t|,
\]
so all nonrepresentative child classes can be assigned pairwise distinct labels outside $\operatorname{range}(\lambda_t)$.
This gives injections
\[
\lambda_a:\mathcal C_a\to[q]
\quad\text{and}\quad
\lambda_b:\mathcal C_b\to[q]
\]
whose ranges are disjoint.
By the induction hypothesis, construct $G[X_a]$ and $G[X_b]$ with these final labels and take their disjoint union.

Consider classes $A\in\mathcal C_a$ and $B\in\mathcal C_b$.
They are either completely adjacent or completely nonadjacent.
Indeed, if $u_0v_0$ is an edge for some $u_0\in A$ and $v_0\in B$,
then every $u\in A$ is adjacent to $v_0$
because $v_0\notin X_a$ and all vertices of $A$ have the same external neighborhood.
For every $v\in B$, the vertex $u$ lies outside $X_b$,
so the common external neighborhood of the vertices in $B$ then implies that $uv$ is an edge.
Thus the existence of one edge forces all pairs in $A\times B$ to be edges.

For every completely adjacent pair $(A,B)$,
apply the clique-width edge-insertion operation between labels $\lambda_a(A)$ and $\lambda_b(B)$.
The two label ranges are disjoint,
so such an operation inserts only edges between the two child blocks and cannot add an edge inside a child.
After all cross edges have been inserted,
relabel every nonrepresentative child class contained in a parent class $Q$ to $\lambda_t(Q)$.
Every source label used in this step is distinct and lies outside $\operatorname{range}(\lambda_t)$,
while different parent classes have different target labels.
The relabelings can therefore be performed sequentially without merging two different parent classes.
The resulting labels are exactly those prescribed by $\lambda_t$, completing the induction.

Apply the strengthened statement at the root, whose unique class can be assigned any label in $[q]$.
This constructs $G$ with at most $q$ labels, and hence $\operatorname{cw}(G)\leq q$.
Finally, minimizing over $T$ proves $\operatorname{cw}(G)\leq\operatorname{jmw}(G)$.
\end{proof}

\begin{remark}
The restriction $|V(G)|\geq2$ in Lemma~\ref{lem:supp-cw-at-most-jmw} is necessary under our convention:
$\operatorname{jmw}(K_1)=0$, whereas the standard clique-width of $K_1$ is $1$.
The graphs produced in the hardness reduction are nontrivial.
\end{remark}

The reverse connection uses the creation order of a linear clique-width expression.

\begin{lemma}
\label[lemma]{lem:supp-jmw-at-most-lcw}
For every graph $G$,
\[
\operatorname{jmw}(G)
\leq
\operatorname{lcw}(G)+1.
\]
\end{lemma}

\begin{proof}
Let $k=\operatorname{lcw}(G)$ and fix a linear $k$-expression for $G$.
Use its sequential presentation in which vertices are added one at a time,
with relabeling and edge-insertion operations interleaved between additions.
Let
\[
v_1,v_2,\ldots,v_m
\]
be the vertex-creation order and put $P_i=\{v_1,\ldots,v_i\}$.

Consider the stage immediately before $v_{i+1}$ is added.
The vertices in $P_i$ use at most $k$ current labels.
If two vertices $u,v\in P_i$ have the same label at this stage,
then no later clique-width operation can separate them:
every later relabeling or edge insertion acts uniformly on a whole label class.
Consequently, $u$ and $v$ have the same final adjacency to every vertex not yet created, and therefore
\[
N_G(u)\cap(V\setminus P_i)
=
N_G(v)\cap(V\setminus P_i).
\]
Every current label class is thus contained in one external-neighborhood class of $P_i$, which proves
\begin{equation}
\label{eq:supp-prefix-mu-bound}
\mu_G(P_i)\leq k.
\end{equation}

Construct a caterpillar decomposition tree in this order:
start with the leaf $v_1$ and, for $i=2,\ldots,m$, join the subtree on $P_{i-1}$ with the singleton leaf $v_i$.
At this join, Equation~\eqref{eq:supp-prefix-mu-bound} and $\mu_G(\{v_i\})=1$ give
\[
\mu_G(P_{i-1})+\mu_G(\{v_i\})
\leq
k+1.
\]
Every internal node satisfies the same bound, so this decomposition tree has JMW at most $k+1$.
Minimizing over all trees yields the claim.
For $|V(G)|=1$, the claim also follows directly from $\operatorname{jmw}(G)=0$.
\end{proof}

Combining the two lemmas, for every graph with at least two vertices,
\begin{equation*}
\operatorname{cw}(G)
\leq
\operatorname{jmw}(G)
\leq
\operatorname{lcw}(G)+1.
\end{equation*}

\subsection{Published Constructions and Constant Bounds}
\label{sec:supp-published-bounds}

We next state precisely the results imported from \citet{fellows2009clique},
translating their notation $\operatorname{cwd}$ and $\operatorname{lin\text{-}cwd}$ into $\operatorname{cw}$ and $\operatorname{lcw}$.

For an integer $q\geq1$, the $q$-clique blow-up $G^{(q)}$ is obtained by replacing every vertex $v$ of $G$ with a clique of size $q$,
completely joining two replacement cliques exactly when their original vertices are adjacent.
Construction~1 and Equation~(3.1) of \citet{fellows2009clique} give
\begin{equation}
\label{eq:supp-blow-up-pathwidth}
\operatorname{pw}(G^{(q)})
=
q\bigl(\operatorname{pw}(G)+1\bigr)-1.
\end{equation}
The same source notes that $G^{(q)}$ remains cobipartite whenever $G$ is cobipartite.

For a graph $F$ with at least two vertices,
let $\mathcal B(F)$ be the graph obtained by replacing each edge $uv\in E(F)$ with three internally vertex-disjoint paths
\[
u-x_i-y_i-v,
\qquad i\in\{1,2,3\},
\]
of length three, using new internal vertices for every path and every original edge.
This is Construction~2 of \citet{fellows2009clique}.
Their Equation~(3.2) states
\begin{equation}
\label{eq:supp-bridge-pw-lcw}
\operatorname{pw}(F)
\leq
\operatorname{lcw}(\mathcal B(F))
\leq
\operatorname{pw}(F)+4.
\end{equation}
If $F$ is cobipartite and has minimum degree at least $2$, their Equations~(3.3)--(3.4) further give
\begin{equation}
\label{eq:supp-bridge-cw-lcw}
\operatorname{cw}(\mathcal B(F))
\leq
\operatorname{lcw}(\mathcal B(F))
\leq
\operatorname{cw}(\mathcal B(F))+18.
\end{equation}
The first inequality in Equation~\eqref{eq:supp-bridge-cw-lcw} is the general inequality $\operatorname{cw}\leq\operatorname{lcw}$;
the nontrivial imported statement is the additive upper bound by $18$ under the stated assumptions.
Finally, the same paper records that Pathwidth recognition remains NP-complete on cobipartite graphs.

The next lemma combines these published bounds with the two connection lemmas proved above.

\begin{lemma}[Constant-gap bridge bound]
\label[lemma]{lem:supp-jmw-pathwidth-gap}
Let $F$ be a cobipartite graph with $|V(F)|\geq2$ and minimum degree at least $2$, and let $H=\mathcal B(F)$.
Then
\[
\operatorname{pw}(F)-18
\leq
\operatorname{jmw}(H)
\leq
\operatorname{pw}(F)+5.
\]
\end{lemma}

\begin{proof}
For the lower bound, Lemma~\ref{lem:supp-cw-at-most-jmw} and Equation~\eqref{eq:supp-bridge-cw-lcw} give
\[
\operatorname{jmw}(H)
\geq
\operatorname{cw}(H)
\geq
\operatorname{lcw}(H)-18.
\]
The left inequality of Equation~\eqref{eq:supp-bridge-pw-lcw} then yields
\[
\operatorname{jmw}(H)
\geq
\operatorname{pw}(F)-18.
\]
For the upper bound, Lemma~\ref{lem:supp-jmw-at-most-lcw} and the right inequality of Equation~\eqref{eq:supp-bridge-pw-lcw} yield
\[
\operatorname{jmw}(H)
\leq
\operatorname{lcw}(H)+1
\leq
\operatorname{pw}(F)+5.
\]
\end{proof}

\subsection{The Optimized Factor-$24$ Reduction}
\label{sec:supp-factor-24-reduction}

We reduce from Pathwidth recognition on cobipartite graphs.
Let $(G,k)$ be an instance, so the question is whether $\operatorname{pw}(G)\leq k$.
We may assume $|V(G)|\geq2$.
Indeed, instances with fewer vertices can be decided directly.
For an explicit constant-size target, let
\[
R_0=
\begin{pmatrix}
1&1\\
1&1
\end{pmatrix}.
\]
Every two-leaf decomposition of $R_0$ has JBP-width $2$.
A directly decided yes-instance can therefore be mapped to $(R_0,2)$ and a directly decided no-instance to $(R_0,1)$.

Construct
\begin{equation}
\label{eq:supp-reduction-construction}
G^\star=G^{(24)},
\qquad
H=\mathcal B(G^\star),
\qquad
K=24(k+1)+4.
\end{equation}
Because $G$ is cobipartite, so is $G^\star$.
Every vertex of $G^\star$ is adjacent to the other $23$ vertices in its replacement clique,
so $\delta(G^\star)\geq23$.
Thus all hypotheses of Lemma~\ref{lem:supp-jmw-pathwidth-gap} are satisfied by the graph $F=G^\star$ sent into the bridge construction.

Equation~\eqref{eq:supp-blow-up-pathwidth} and Lemma~\ref{lem:supp-jmw-pathwidth-gap} give the explicit interval
\begin{equation}
\label{eq:supp-amplified-gap}
24\bigl(\operatorname{pw}(G)+1\bigr)-19
\leq
\operatorname{jmw}(H)
\leq
24\bigl(\operatorname{pw}(G)+1\bigr)+4.
\end{equation}

\begin{lemma}[Threshold preservation]
\label[lemma]{lem:supp-threshold-preservation}
For the construction in Equation~\eqref{eq:supp-reduction-construction},
\[
\operatorname{pw}(G)\leq k
\quad\Longleftrightarrow\quad
\operatorname{jmw}(H)\leq K.
\]
\end{lemma}

\begin{proof}
If $\operatorname{pw}(G)\leq k$, then the upper bound in Equation~\eqref{eq:supp-amplified-gap} gives
\[
\operatorname{jmw}(H)
\leq
24\bigl(\operatorname{pw}(G)+1\bigr)+4
\leq
24(k+1)+4
=K.
\]

Conversely, suppose $\operatorname{jmw}(H)\leq K$.
The lower bound in Equation~\eqref{eq:supp-amplified-gap} gives
\[
24\bigl(\operatorname{pw}(G)+1\bigr)-19
\leq
24(k+1)+4.
\]
After rearranging,
\[
24\bigl(\operatorname{pw}(G)-k\bigr)
\leq
23.
\]
The quantity $\operatorname{pw}(G)-k$ is an integer.
If it were at least $1$, the left-hand side would be at least $24$, a contradiction.
Thus $\operatorname{pw}(G)\leq k$.
\end{proof}

For completeness, the construction has polynomial output size.
If $G$ has $s$ vertices and $e$ edges, then $G^\star$ has $24s$ vertices and
\[
s\binom{24}{2}+24^2e
\]
edges.
Writing this latter quantity as $e^\star$, the bridge graph has $24s+6e^\star$ vertices and $9e^\star$ edges.
Because $24$ is a constant and $e=O(s^2)$, the graph $H$ has polynomial size.
The explicit matrix $R_H$ has $|V(H)|^2$ constant-bit entries,
and the binary encoding of $K$ also has polynomial length.

\subsection{NP-Completeness}

We can now prove the decision theorem in the exact input model used in the main paper.

\begin{theorem}
\label{thm:supp-jbp-width-np-complete}
\textsc{JBP-Width} is NP-complete,
even for symmetric matrices with diagonal entries $1$ and off-diagonal entries in $\{1,2\}$.
\end{theorem}

\begin{proof}
First consider membership in NP.
An instance consists of an explicitly represented symmetric rational matrix $R\in\mathbb Q^{p\times p}$ and a nonnegative integer $k$.
A certificate is a rooted full binary tree with $p$ leaves bijectively labeled by $[p]$;
it has $2p-1$ nodes and hence polynomial encoding length.

Given the tree, compute every leaf set $X_t$ bottom-up.
For each node $t$ and each $i\in X_t$, restrict row $i$ of $R$ to the coordinates in $[p]\setminus X_t$.
Under the encoding convention above, equality of two restricted rows can be tested exactly in polynomial time.
Sorting or pairwise comparison therefore determines $d_R(X_t)$ in polynomial time.
Scanning the internal nodes then computes
\[
\max_{t\in V_{\text{internal}}(T)}
\bigl(d_R(X_{a(t)})+d_R(X_{b(t)})\bigr)
\]
and verifies whether it is at most $k$.
For $p=1$, the stipulated value is $0$ and is also immediately verifiable.
Thus \textsc{JBP-Width} belongs to NP.

For NP-hardness, take a cobipartite Pathwidth instance $(G,k)$ and construct $G^\star$, $H$,
and $K$ as in Equation~\eqref{eq:supp-reduction-construction}.
Output the matrix instance $(R_H,K)$ from Lemma~\ref{lem:supp-graph-matrix}.
The size analysis above shows that this is a polynomial-time many-one reduction,
and the output matrix satisfies the claimed restrictions.
By Lemmas~\ref{lem:supp-threshold-preservation} and~\ref{lem:supp-graph-matrix},
\[
\begin{aligned}
\operatorname{pw}(G)\leq k
&\quad\Longleftrightarrow\quad
\operatorname{jmw}(H)\leq K\\
&\quad\Longleftrightarrow\quad
\jbpw(R_H)\leq K.
\end{aligned}
\]
Pathwidth recognition is NP-hard even on cobipartite graphs \citep{fellows2009clique},
so \textsc{JBP-Width} is NP-hard under the stated matrix restrictions.
Together with membership in NP, this proves NP-completeness.
\end{proof}

The direct consequence for the algorithm in the main paper concerns the derived direct-join upper bound,
not an unconditional lower bound on every possible implementation.

\begin{corollary}
\label[corollary]{cor:supp-exponent-selection}
Given an explicitly represented interaction matrix $R$,
finding a decomposition tree that minimizes the principal domain-size exponent $\jbpw(T,R)$ in the direct child-state-pair enumeration bound is NP-hard.
\end{corollary}

\begin{proof}
Suppose a polynomial-time algorithm always returned a tree $T^\star$ satisfying $\jbpw(T^\star,R)=\jbpw(R)$.
Given a \textsc{JBP-Width} instance $(R,k)$, run this algorithm,
compute $\jbpw(T^\star,R)$ by the polynomial verification procedure above,
and answer yes exactly when the result is at most $k$.
This would solve the NP-complete decision problem in polynomial time.
\end{proof}

\begin{remark}[Scope of the corollary]
The corollary applies to minimizing the exponent in the dense,
direct state-pair enumeration bound analyzed in the main paper.
The explicitly represented compiled interaction matrix is part of the input;
the result does not concern the data complexity of any fixed \ufotwo{} sentence.
It does not prove that every implementation takes time $\Omega(n^{\jbpw(T,R)})$:
sparse tables, zero interactions, caching, specialized convolutions,
or other algebraic structure may reduce actual running time.
It also does not imply that minimizing $\bpw$ is NP-hard.
\end{remark}

\section{Search for a Boundary Profile Decomposition Tree}
\label{app:decomposition-search}

This section describes the basic singleton-leaf binary-tree portfolio underlying the implementation;
the additional implementation conventions are stated below.
The search depends only on $R$ and returns a rooted full binary tree whose leaves are the cell indices $[p]$.
It constructs three heuristic candidate trees and, when $p\leq12$, an exact subset-cost candidate,
and selects one using the same domain-independent comparison throughout the search.
\cref{alg:supp-decomposition-search} gives an overview before the search key and the four constructors are described in detail.

\begin{algorithm}[tbp]
\caption{Portfolio search for a boundary profile decomposition tree}
\label{alg:supp-decomposition-search}
\begin{algorithmic}[1]
\REQUIRE Symmetric interaction matrix $R$ indexed by $[p]$
\STATE $T_{\mathrm{tail}}\gets\textsc{TailCaterpillar}(R)$
\STATE $T_{\mathrm{greedy}}\gets\textsc{Agglomerative}(\{\operatorname{leaf}(i):i\in[p]\})$
\STATE $T_{\mathrm{comp}}\gets\textsc{ComponentGuided}(R)$
\STATE $\mathcal C\gets\{T_{\mathrm{tail}},T_{\mathrm{greedy}},T_{\mathrm{comp}}\}$
\IF{$p\leq12$}
\STATE $T_{\mathrm{exact}}\gets\textsc{ExactSubsetCost}(R)$
\STATE $\mathcal C\gets\mathcal C\cup\{T_{\mathrm{exact}}\}$
\ENDIF
\STATE Remove trees with duplicate canonical representations from $\mathcal C$
\RETURN $\arg\min_{T\in\mathcal C}\kappa_R(T)$
\end{algorithmic}
\end{algorithm}

\subsection{Comparing Candidate Trees}

For disjoint nonempty blocks $A$ and $B$, let $h_R(A,B)$ count their non-unit cross-class interactions:
\begin{equation*}
h_R(A,B)
=
\left|
\left\{
(P,Q)\in\BP_R(A)\times\BP_R(B):
r_{P,Q}\neq1
\right\}
\right|.
\end{equation*}
Here, $r_{P,Q}=r_{i,j}$ for any $i\in P$ and $j\in Q$, which is well-defined by boundary equivalence.
The same definitions apply when $A$ and $B$ are the root blocks of two partial trees.

For a full or partial decomposition tree $T$, recall the definitions of JBP-width and BP-width:
\begin{align*}
q_R(T)
&=
\max_{t\in V_{\text{internal}}(T)}
\left(
d_R(X_{a(t)})+d_R(X_{b(t)})
\right),\\
d_R(T)
&=
\max_{t\in T}d_R(X_t).
\end{align*}
We set $q_R(T)=0$ when $T$ is a single leaf.
The search also records the cumulative number of non-unit cross-class interactions and the cumulative child-size imbalance:
\begin{align*}
h_R(T)&=\sum_{t\in V_{\text{internal}}(T)}h_R(X_{a(t)},X_{b(t)}),\\
b(T)&=\sum_{t\in V_{\text{internal}}(T)}\bigl||X_{a(t)}|-|X_{b(t)}|\bigr|.
\end{align*}
Candidate trees are compared lexicographically using
\begin{equation*}
\kappa_R(T)
=
\bigl(q_R(T),d_R(T),h_R(T),b(T),\operatorname{canon}(T)\bigr).
\end{equation*}
Thus, the search first minimizes JBP-width, then BP-width, and uses the remaining coordinates only to break ties.
For a complete tree, $q_R(T)=\jbpw(T,R)$ and $d_R(T)=\bpw(T,R)$.
The canonical representation of a leaf is its cell index,
while the canonical representation of a join recursively sorts the representations of its two children.
Consequently, exchanging the children of any join does not change the comparison.

\paragraph{Computing the key.}
Every coordinate of $\kappa_R(T)$ can be obtained from the boundary partitions of the blocks appearing in $T$.
For a block $X$, the search constructs $\BP_R(X)$ by grouping the rows of $R$ that become identical after restriction to $[p]\setminus X$.
The same block can appear in many tentative joins,
so its boundary partition is computed once and reused whenever the block is revisited.
Likewise, $h_R(A,B)$ is reused whenever the same two child blocks are compared.
These cached quantities affect only the cost of the search and do not change the comparison key.

\subsection{Candidate Tree Constructors}

We first introduce the three heuristic constructors
and then the exact subset-cost constructor used for small cell sets.

\subsubsection{Two-Step Tail-Caterpillar Search.}

The tail-caterpillar heuristic constructs a linear order of the cells and converts the order into a caterpillar decomposition.
At an intermediate step, let $P$ be the cells already placed in the prefix and let $S=[p]\setminus P$ be the remaining cells.
The search maintains the set of distinct interaction signatures exposed by $P$ toward $S$:
\begin{equation*}
\Sigma(P,S)
=
\left\{
\left(r_{u,v}\right)_{v\in S}:u\in P
\right\}.
\end{equation*}
When $P=\varnothing$, this signature set is empty.
For any signature set $\Sigma$ indexed by $S$ and any $i\in S$, define the update
\begin{equation*}
\operatorname{upd}_R(\Sigma,i,S)
=
\left\{
\left.\boldsymbol{\sigma}\right|_{S\setminus\{i\}}:
\boldsymbol{\sigma}\in\Sigma
\right\}
\cup
\left\{
\left(r_{i,v}\right)_{v\in S\setminus\{i\}}
\right\}.
\end{equation*}
The update removes the coordinate of $i$ from every existing signature and inserts the signature of $i$ toward the shortened remainder.
For a tentative next cell $i\in S$, write $P_i=P\cup\{i\}$, $S_i=S\setminus\{i\}$, and
\begin{equation*}
\Sigma_i
=
\operatorname{upd}_R(\Sigma(P,S),i,S).
\end{equation*}
The equality $\Sigma_i=\Sigma(P_i,S_i)$ is an invariant of the construction.
Consequently, the one-step score
\begin{equation*}
s_1(i)
=
|\Sigma_i|
=
d_R(P_i)
\end{equation*}
is the number of boundary classes exposed by the enlarged prefix.
The heuristic then evaluates one more addition without committing to it:
\begin{equation*}
s_2(i)
=
\min_{j\in S_i}
\left|
\operatorname{upd}_R(\Sigma_i,j,S_i)
\right|
=
\min_{j\in S_i}d_R(P_i\cup\{j\}).
\end{equation*}
The next cell is the lexicographic minimizer of $(s_2(i),s_1(i),i)$.
After selecting $i$, the search replaces $(P,S,\Sigma(P,S))$ by $(P_i,S_i,\Sigma_i)$ and repeats until one cell remains.
Appending the final cell produces an order $i_1,\ldots,i_p$.
Algorithm~\ref{alg:supp-tail-caterpillar} gives the complete ordering procedure.

\begin{algorithm}[tbp]
\caption{Two-step tail-caterpillar search}
\label{alg:supp-tail-caterpillar}
\begin{algorithmic}[1]
\REQUIRE Symmetric interaction matrix $R$ indexed by $[p]$
\STATE $P\gets\varnothing$, $S\gets[p]$, $\Sigma\gets\varnothing$, and $\pi\gets()$
\WHILE{$|S|>1$}
\FOR{$i\in S$ in increasing order}
\STATE $S_i\gets S\setminus\{i\}$
\STATE $\Sigma_i\gets\operatorname{upd}_R(\Sigma,i,S)$
\STATE $s_1(i)\gets|\Sigma_i|$
\STATE $s_2(i)\gets\min_{j\in S_i}\left|\operatorname{upd}_R(\Sigma_i,j,S_i)\right|$
\ENDFOR
\STATE $i^\star\gets\arg\min_{i\in S}(s_2(i),s_1(i),i)$
\STATE Append $i^\star$ to $\pi$
\STATE $P\gets P\cup\{i^\star\}$, $S\gets S\setminus\{i^\star\}$, and $\Sigma\gets\Sigma_{i^\star}$
\ENDWHILE
\STATE Append the unique element of $S$ to $\pi$
\RETURN The left-associated caterpillar induced by $\pi$
\end{algorithmic}
\end{algorithm}

The returned caterpillar is the left-associated tree
\begin{equation*}
T_{\mathrm{tail}}
=
\bigl(\cdots((i_1,i_2),i_3),\ldots,i_p\bigr).
\end{equation*}
At the join that adds $i_k$, the two child dimensions are $d_R(\{i_k\})=1$ and $d_R(\{i_1,\ldots,i_{k-1}\})$.
The lookahead therefore favors prefixes that expose few boundary classes at the subsequent joins.
At a stage with $|S|=m$, the heuristic evaluates $m(m-1)$ tentative two-step updates.
Summing over all stages gives $O(p^3)$ signature-set updates,
separate from the cost of manipulating the signatures themselves.

\subsubsection{Greedy Agglomerative Search.}

The greedy-agglomerative heuristic starts with a forest of singleton leaves.
For every unordered pair of current trees $T_a$ and $T_b$,
the search forms the partial tree $(T_a,T_b)$ and evaluates $\kappa_R((T_a,T_b))$.
It replaces the pair with the lexicographically smallest joined tree and orders the resulting forest canonically before the next iteration.
The process stops when the forest contains one tree.
Algorithm~\ref{alg:supp-greedy-agglomeration} gives the complete procedure and also applies
when the initial forest contains previously constructed subtrees rather than singleton leaves.

\begin{algorithm}[tbp]
\caption{Greedy agglomerative search}
\label{alg:supp-greedy-agglomeration}
\begin{algorithmic}[1]
\REQUIRE A nonempty forest $\mathcal F$ of pairwise disjoint decomposition trees
\STATE Sort $\mathcal F$ by canonical representation
\WHILE{$|\mathcal F|>1$}
\STATE $(T_a,T_b)\gets\arg\min_{\{T,T'\}\subseteq\mathcal F}\kappa_R((T,T'))$
\STATE $\mathcal F\gets(\mathcal F\setminus\{T_a,T_b\})\cup\{(T_a,T_b)\}$
\STATE Sort $\mathcal F$ by canonical representation
\ENDWHILE
\RETURN The unique tree in $\mathcal F$
\end{algorithmic}
\end{algorithm}

The key of a tentative join includes all internal nodes already present in both children,
rather than only the newly created join.
The heuristic therefore preserves a good prefix of each child tree
while comparing alternative ways to combine the current forest.
Across forest sizes $p,p-1,\ldots,2$, the heuristic evaluates $O(p^3)$ candidate merges,
excluding the cost of constructing boundary partitions and search keys.

\subsubsection{Component-Guided Search.}

The component-guided heuristic forms a graph with one vertex per cell and an edge $\{i,j\}$
exactly when $r_{i,j}\neq1$.
Let $K_1,\ldots,K_m$ be its connected components.
For each $K_\ell$, the heuristic applies greedy agglomeration to the singleton leaves indexed by $K_\ell$.
It then applies greedy agglomeration once more to the resulting component trees.
Every interaction between two distinct components equals $1$,
so the final stage introduces only neutral cross-component interactions.
The component-guided order therefore resolves the non-unit interaction structure inside each component before joining different components.
Algorithm~\ref{alg:supp-component-guided} makes the two levels of agglomeration explicit.

\begin{algorithm}[t]
\caption{Component-guided search}
\label{alg:supp-component-guided}
\begin{algorithmic}[1]
\REQUIRE Symmetric interaction matrix $R$ indexed by $[p]$
\STATE Construct $G_R=([p],E_R)$ with $\{i,j\}\in E_R$ iff $i\neq j$ and $r_{i,j}\neq1$
\STATE Compute the connected components $K_1,\ldots,K_m$ of $G_R$
\FOR{$\ell=1,\ldots,m$}
\STATE $T_\ell\gets\textsc{Agglomerative}(\{\operatorname{leaf}(i):i\in K_\ell\})$
\ENDFOR
\RETURN $\textsc{Agglomerative}(\{T_1,\ldots,T_m\})$
\end{algorithmic}
\end{algorithm}

The construction does not assume that all cells inside a component must remain together in every good decomposition.
It merely contributes one candidate with that topology to the portfolio, while the tail-caterpillar,
greedy-agglomerative, and exact subset-cost constructors remain free to interleave cells from different components.

\subsubsection{Exact Subset-Cost Search.}

For small cell sets, the planner uses subset dynamic programming to construct a candidate with minimum JBP-width.
For every nonempty subset $X\subseteq[p]$,
let $D_X$ denote the retained partial decomposition tree whose leaf set is $X$.
Singleton subsets provide the base cases:
\begin{equation*}
D_{\{i\}}=\operatorname{leaf}(i).
\end{equation*}
The remaining subsets are processed in increasing order of cardinality.
For $|X|\geq2$, the recurrence is
\begin{equation}
\label{eq:supp-exact-subset-recurrence}
D_X
\in
\arg\min_{\substack{\varnothing\neq A\subsetneq X\\ \min(X)\in A}}
\kappa_R\bigl((D_A,D_{X\setminus A})\bigr).
\end{equation}
The condition $\min(X)\in A$ selects one orientation of each unordered bipartition $\{A,X\setminus A\}$.
Because both child entries have already been constructed,
the recurrence retains one deterministic representative for every nonempty subset.
Algorithm~\ref{alg:supp-exact-subset-cost} gives the complete procedure.

\begin{algorithm}[tbp]
\caption{Exact subset-cost search}
\label{alg:supp-exact-subset-cost}
\begin{algorithmic}[1]
\REQUIRE Symmetric interaction matrix $R$ indexed by $[p]$
\FOR{$i\in[p]$}
\STATE $D_{\{i\}}\gets\operatorname{leaf}(i)$
\ENDFOR
\FOR{$s=2,\ldots,p$}
\FOR{each $X\subseteq[p]$ with $|X|=s$ in lexicographic order}
\STATE $D_X\gets
\arg\min_{\substack{\varnothing\neq A\subsetneq X\\ \min(X)\in A}}
\kappa_R\bigl((D_A,D_{X\setminus A})\bigr)$
\ENDFOR
\ENDFOR
\RETURN $D_{[p]}$
\end{algorithmic}
\end{algorithm}

To state the exactness of the leading coordinate, define
\begin{equation*}
q_R^\star(X)
=
\min_{\substack{T\text{ partial decomposition tree}\\
                 \text{with leaf set }X}}
q_R(T).
\end{equation*}
For a singleton, $q_R^\star(\{i\})=0$.
For $|X|\geq2$, the root split of any such tree yields
\begin{equation}
\label{eq:supp-exact-subset-width}
\begin{aligned}
q_R^\star(X)
={}&
\min_{\substack{\varnothing\neq A\subsetneq X\\ \min(X)\in A}}
\max\Bigl\{
q_R^\star(A),q_R^\star(X\setminus A),\\
&\qquad d_R(A)+d_R(X\setminus A)
\Bigr\}.
\end{aligned}
\end{equation}
Induction on $|X|$ therefore shows that $q_R(D_X)=q_R^\star(X)$.
In particular, $D_{[p]}$ minimizes JBP-width because
$q_R(D_{[p]})=\jbpw(D_{[p]},R)$.
The remaining coordinates of $\kappa_R$ deterministically choose the retained representative
when candidate joins have the same leading width.

Across all subsets, the recurrence evaluates $O(3^p)$ candidate joins and stores $O(2^p)$ partial trees,
excluding the cost of constructing boundary partitions and search keys.
The implementation therefore includes this candidate only when $p\leq12$.

\subsection{Selecting the Returned Tree}

The candidate constructors may return the same topology.
The search first removes candidates with duplicate canonical representations
and then returns the remaining tree with minimum $\kappa_R$.
The tail heuristic specializes in narrow prefix interfaces, greedy agglomeration can form non-caterpillar subtrees,
and the component-guided heuristic exploits neutral separations in $R$.
Comparing these heuristic candidates avoids committing to one structural assumption.
Within this basic portfolio, when $p\leq12$,
the exact subset-cost candidate guarantees that the returned singleton-leaf tree has minimum JBP-width.
The result is deterministic for a fixed ordering of the cells and interaction values.
For $p>12$, the returned tree is heuristic and provides no approximation guarantee for optimal JBP-width.

\subsection{Implementation Conventions}
\label{app:implementation-conventions}

The released numerical kernel uses factorial-scaled messages
$G_t(\mathbf c)=|\mathbf c|!F_t(\mathbf c)$ rather than storing the normalized tables $F_t$ directly.
Consequently, a leaf stores $W(C_i)^k r_{i,i}^{\binom{k}{2}}$.
For a join with $m_a=|\boldsymbol\alpha|$, $m_b=|\boldsymbol\gamma|$, and $m=m_a+m_b$, its update multiplies
$G_a(\boldsymbol\alpha)G_b(\boldsymbol\gamma)\Lambda_t(\boldsymbol\alpha,\boldsymbol\gamma)$
by $\binom{m}{m_a}$.
This is algebraically identical to the normalized recurrence because
\[
\binom{m}{m_a}G_a(\boldsymbol\alpha)G_b(\boldsymbol\gamma)
=m!F_a(\boldsymbol\alpha)F_b(\boldsymbol\gamma).
\]
The count of each compiled component is therefore $G_r((n))$, without another factorial multiplication;
the solver combines components with their compiled branch weights.

Beyond the basic portfolio, the implementation contracts symmetric cliques in its component-guided candidate and constructs candidates that isolate a greedily chosen block of mutually neutral cells with exponential local tables.
The latter block is joined to a tail-caterpillar or agglomerative remainder,
or evaluated directly when it contains every cell.
These specialized block evaluations preserve the same subproblem sum;
their eligibility also depends on local weights and self-interactions.
The basic singleton-leaf exact candidate remains available for $p\leq12$ under the default structural key.
However, the implementation diagnostic \texttt{join\_width} counts only explicit binary joins after contraction
and uses $1$ when none remain.
It need not equal JBP-width after expanding every block into singleton leaves:
a two-cell independent block can have diagnostic value $1$, whereas any two-leaf decomposition has JBP-width $2$.
The formal width theorem and exactness statement above refer to the basic singleton-leaf trees;
contracted diagnostics are not substituted into that theorem.

Input templates retain the compiled cell data and decomposition topology across domain sizes.
Instantiation rebuilds the domain-sized local tables, and each numerical evaluation creates fresh messages;
this implements topology reuse, not a cache of all $G_t$ table entries across different domain sizes.
Power and projection caches inside a single evaluation are distinct from such cross-domain table reuse.

\section{Benchmark Problem Instances}
\label{app:benchmark-instances}

This section gives the details of the benchmark problem instances used in our experiments.
Unless stated otherwise, every predicate has positive and negative literal weights \((1,1)\).
We use the abbreviations
\begin{align*}
  \operatorname{Irr}(R)&:=\forall x\,\neg R(x,x),\\
  \operatorname{Sym}(R)&:=\forall x\forall y\,
      (R(x,y)\rightarrow R(y,x)),\\
  \operatorname{One}(A_1,\ldots,A_k)&:=
      \left(\bigvee_{i=1}^{k}A_i\right)
      \land\bigwedge_{1\leq i<j\leq k}\neg(A_i\land A_j).
\end{align*}

\subsection{Sparse-Interaction Families}

These four synthetic families isolate the composition structure exploited by BP-DP.
For each cell interaction graph \(H\),
introduce unary cell-indicator predicates \(C_1,\ldots,C_8\) and one binary predicate \(E\).
The eight valid cells are fixed by requiring exactly one cell indicator to hold for every element:
\[
  \operatorname{Cells}_8:=
  \forall x\,\operatorname{One}
  (C_1(x),\ldots,C_8(x)).
\]
For an unordered cell pair \(\{i,j\}\), define
\begin{align*}
  D_{ij}(x,y):=
  {}&(C_i(x)\land C_j(y))\lor(C_j(x)\land C_i(y)),\\
  \mathcal A_H(x,y):=
  {}&\bigvee_{\{i,j\}\in E(H)}D_{ij}(x,y).
\end{align*}
The complete input sentence is
\begin{align*}
  \Gamma_H:={}&
  \operatorname{Cells}_8
  \land\operatorname{Irr}(E)
  \land\operatorname{Sym}(E)\\
  &{}\land\forall x\forall y\,
     (E(x,y)\rightarrow\mathcal A_H(x,y)).
\end{align*}
Thus \(E\) may hold only between elements assigned to adjacent cells in \(H\).
With unit literal weights, each permitted unordered pair has two assignments compatible with symmetry,
giving $r_{i,j}=2$ on edges of $H$ and $r_{i,j}=1$ otherwise.
\cref{tab:supp-sparse-inputs} shows the exact edge sets for the four sparse-interaction families,
where $i\!-\!j$ denotes the unordered edge \(\{i,j\}\).

\begin{table*}[tbp]
  \centering

  \small
  \setlength{\tabcolsep}{5pt}
  \begin{tabular}{@{}lp{0.75\textwidth}@{}}
    \toprule
    Family & Exact edge set \(E(H)\) \\
    \midrule
    Cell path &
    \(\{1\!-\!2,2\!-\!3,3\!-\!4,4\!-\!5,5\!-\!6,6\!-\!7,7\!-\!8\}\) \\
    Cell binary tree &
    \(\{1\!-\!2,1\!-\!3,2\!-\!4,2\!-\!5,3\!-\!6,3\!-\!7,4\!-\!8\}\) \\
    Cell cycle &
    \(\{1\!-\!2,2\!-\!3,3\!-\!4,4\!-\!5,5\!-\!6,6\!-\!7,7\!-\!8,8\!-\!1\}\) \\
    Cell asymmetric &
    \(\{1\!-\!2,1\!-\!5,1\!-\!6,1\!-\!7,
    2\!-\!4,2\!-\!5,2\!-\!7,3\!-\!4,3\!-\!5,3\!-\!7,
    4\!-\!6,4\!-\!7,5\!-\!7,5\!-\!8,6\!-\!7,6\!-\!8,7\!-\!8\}\) \\
    \bottomrule
  \end{tabular}
  \caption{Interaction graphs for the four sparse-interaction families}
  \label{tab:supp-sparse-inputs}
\end{table*}


\subsection{Combinatorial Structures}

The following 19 families are based on the combinatorial benchmark suites studied in the \fastwfomc{}~\citep{van2021faster} and \textsc{Incremental3}~\citep{sun_fast_2026} papers.
They comprise standard counting problems together with coupled color--degree variants.
To state their original \ctwo{} inputs compactly, let
\begin{align*}
  \operatorname{Out}_1(R)&:=\forall x\exists^{=1}y\,R(x,y),\\
  \operatorname{In}_1(R)&:=\forall y\exists^{=1}x\,R(x,y),\\
  \operatorname{Reg}_d(E)&:=
      \operatorname{Irr}(E)\land\operatorname{Sym}(E)\\
      &\quad{}\land\forall x\exists^{=d}y\,E(x,y),\\
  \operatorname{Proper}_c(E,\boldsymbol C)&:=
      \operatorname{Irr}(E)\land\operatorname{Sym}(E)\\
      &\quad{}\land\forall x\,
      \operatorname{One}(C_1(x),\ldots,C_c(x))\\
      &\quad{}\land\forall x\forall y\biggl(E(x,y)\rightarrow\\
      &\qquad\qquad\bigwedge_{i=1}^{c}\neg(C_i(x)\land C_i(y))\biggr),\\
  \operatorname{DisjointPM}_k(\boldsymbol E)&:=
      \bigwedge_{i=1}^{k}\operatorname{Reg}_1(E_i)\\
      &\quad{}\land\bigwedge_{1\leq i<j\leq k}\forall x\forall y\\
      &\qquad\qquad\bigl(\neg E_i(x,y)\lor\neg E_j(x,y)\bigr).
\end{align*}

\cref{tab:supp-original-sentences} gives every original \ctwo{} sentence before the \ufotwo{} reduction and fixes all family parameters.
As stated in the main text, BP-DP and \fastwfomc{} use the same reduction~\citep{toth2024complexity} to \ufotwo{},
whereas \textsc{Incremental3} evaluates the original \ctwo{} input.

\begin{table*}[t]
  \centering

  \small
  \renewcommand{\arraystretch}{1.16}
  \begin{tabular}{@{}>{\raggedright\arraybackslash}p{0.30\textwidth}>{\raggedright\arraybackslash}p{0.44\textwidth}>{\raggedright\arraybackslash}p{0.20\textwidth}@{}}
    \toprule
    Family and parameters & Original input sentence & Counted structures \\
    \midrule
    Permutations &
    \(\operatorname{Out}_1(P)\land\operatorname{In}_1(P)\) &
    Bijections. \\
    Endofunctions &
    \(\operatorname{Out}_1(F)\) &
    Total endofunctions. \\
    Derangements &
    \(\operatorname{Irr}(F)\land
      \operatorname{Out}_1(F)\land\operatorname{In}_1(F)\) &
    Fixed-point-free permutations. \\
    Loopless digraphs without isolates &
    \(\operatorname{Irr}(E)\land
      \forall x\exists y\,(E(x,y)\lor E(y,x))\) &
    Directed graphs with no isolated vertex. \\
    Properly \(c\)-colored graphs, \(c\in\{2,3,4,5\}\) &
    \(\operatorname{Proper}_c(E,\boldsymbol C)\) &
    Simple graphs with a labeled proper coloring. \\
    \(d\)-regular graphs, \(d\in\{2,3,4\}\) &
    \(\operatorname{Reg}_d(E)\) &
    Simple undirected regular graphs. \\
    \(k\) edge-disjoint perfect matchings, \(k\in\{2,3,4\}\) &
    \(\operatorname{DisjointPM}_k(\boldsymbol E)\) &
    Ordered tuples of edge-disjoint perfect matchings. \\
    Properly \(c\)-colored \(d\)-regular graphs,
    \((c,d)\in\{(3,3),(4,3),(5,3),(4,2),(4,4)\}\) &
    \(\operatorname{Proper}_c(E,\boldsymbol C)
      \land\operatorname{Reg}_d(E)\) &
    Graphs satisfying both color and degree constraints. \\
    \bottomrule
  \end{tabular}
  \caption{Original \ctwo{} inputs for the combinatorial benchmark}
  \label{tab:supp-original-sentences}
\end{table*}

\subsection{Relational Models}

This group contains the native Friends--Smokers WFOMC input and four weighted MLN inputs.
For the MLNs, a line \(\theta:\phi(\boldsymbol x)\) assigns a factor \(e^\theta\) to each grounding that satisfies \(\phi\),
and a factor \(1\) otherwise.
The implementation realizes this convention with a fresh feature predicate \(A_\phi(\boldsymbol x)\),
the hard definition \(A_\phi(\boldsymbol x)\leftrightarrow\phi(\boldsymbol x)\),
and literal weights \((e^\theta,1)\).
All free variables shown below are universally closed, and all base predicates retain unit literal weights.

\paragraph{Friends--Smokers.}
Let \(F(x,y)\) mean that \(x\) and \(y\) are friends, let \(S(x)\) mean that \(x\) smokes,
and let \(A(x,y)\) be the weighted feature.
The exact native WFOMC input is
\begin{align*}
  \Gamma_{\mathrm{FS}}={}&
  \operatorname{Irr}(F)\land\operatorname{Sym}(F)
  \land\forall x\exists y\,F(x,y)\\
  &{}\land\forall x\forall y
  \left[A(x,y)\leftrightarrow\bigl((F(x,y)\land S(x))\rightarrow S(y)\bigr)
  \right],
\end{align*}
with \((w(A),\bar w(A))=(2.7,1)\).

\paragraph{IMDB WorkedUnder.}
The MLN borrowed from \citet{mihalkova2007mapping}:
\[
\begin{array}{r@{\ :\ }l}
1.5 & \mathsf{Director}(x)\lor\mathsf{Actor}(x),\\
0.1 & \mathsf{MovieMember}(y,x)\lor\neg\mathsf{Director}(x),\\
1.3 & \neg\mathsf{WorkedUnder}(x,y)\lor\neg\mathsf{Director}(x).
\end{array}
\]
There are no additional hard formulas.
The source MLN has separate person and movie domains;
the benchmark flattens them to the single finite domain used by all three evaluators.

\paragraph{ID2 gene regulation.}
This MLN contains a hard rule:
\[
  \forall x\,
  \operatorname{One}
  (\mathsf{SiID2Level3}(x),\mathsf{SiID2Other}(x)).
\]
The two soft formulas adapted from the learned rules reported by \citet{brouard2013learning} are
\begin{align*}
1.00:\quad&
\mathsf{PlasmaMembrane}(y)\land
\mathsf{SiID2Level3}(y)\\[-1mm]
&{}\land\mathsf{SiID2Level3}(x)
\rightarrow\mathsf{Regulates}(x,y),\\
1.00:\quad&
\mathsf{CellProliferation}(y)\\[-1mm]
&{}\land\mathsf{NegativeRegulationCellProliferation}(x)\\[-1mm]
&{}\rightarrow\mathsf{Regulates}(x,y).
\end{align*}
Attribute values absent from this fragment are represented by \(\mathsf{SiID2Other}\).
Because the paper does not report individual numerical weights for these displayed rules,
the benchmark normalizes both to \(1.00\) and adds no other priors.

\paragraph{Academic Advising.}
This MLN is adapted from the UW-CSE academic-department model used by \citet{richardson2006markov};
it retains the student/faculty roles, advising relation, and research-area organization of the source model.
The following reduced formulas and their weights are benchmark-specific.
The MLN contains the hard rules
\begin{align*}
\Gamma_{\mathrm{AA}}^{\mathrm{hard}}:={}&
\forall x\,\operatorname{One}\bigl(
  \mathsf{Faculty}(x),\mathsf{Student}(x)\bigr)\\
&{}\land\forall x\,\operatorname{One}\bigl(
  \mathsf{AI}(x),\mathsf{Systems}(x),\\[-1mm]
&\hspace{19mm}
   \mathsf{Theory}(x),\mathsf{Graphics}(x)\bigr)\\
&{}\land\operatorname{Irr}(\mathsf{Advises})\\
&{}\land\forall x\forall y\,
  \bigl(\mathsf{Advises}(x,y)\rightarrow\\[-1mm]
&\hspace{20mm}
  (\mathsf{Faculty}(x)\land\mathsf{Student}(y))\bigr).
\end{align*}
Its binary soft formulas are
\[
\begin{array}{r@{\ :\ }l}
-0.40 & \mathsf{Advises}(x,y),\\
1.45 & \mathsf{Advises}(x,y)\land\mathsf{AI}(x)
        \rightarrow\mathsf{AI}(y),\\
1.10 & \mathsf{Advises}(x,y)\land\mathsf{Systems}(x)
        \rightarrow\mathsf{Systems}(y),\\
0.85 & \mathsf{Advises}(x,y)\land\mathsf{Theory}(x)
        \rightarrow\mathsf{Theory}(y),\\
0.65 & \mathsf{Advises}(x,y)\land\mathsf{Graphics}(x)
        \rightarrow\mathsf{Graphics}(y).
\end{array}
\]
The unary soft formulas are \(\theta:P(x)\), with
\[
\begin{gathered}
\begin{array}{c|rr}
P & \mathsf{Faculty} & \mathsf{Student}\\
\hline
\theta & 0.18 & -0.12
\end{array}\\[1mm]
\begin{array}{c|rrrr}
P & \mathsf{AI} & \mathsf{Systems} & \mathsf{Theory} & \mathsf{Graphics}\\
\hline
\theta & 0.16 & 0.07 & -0.04 & -0.11
\end{array}
\end{gathered}
\]

\paragraph{WebKB link classification.}
This MLN is from the WebKB collective webpage-classification model of \citet{taskar2002discriminative},
which couples webpage labels through hyperlinks.
The source model uses five labels---student, faculty, course, project,
and other---whereas our benchmark uses the following eight-class vocabulary and benchmark-specific formulas and weights.
Let
\begin{align*}
\boldsymbol K:=(&\mathsf{Student},\mathsf{Faculty},
\mathsf{Staff},\mathsf{Department},\\[-1mm]
&\mathsf{Course},\mathsf{Project},
\mathsf{Publication},\mathsf{Other}).
\end{align*}
The hard input is
\[
  \Gamma_{\mathrm{WebKB}}^{\mathrm{hard}}=
  \forall x\,\operatorname{One}(K_1(x),\ldots,K_8(x))
  \land\operatorname{Irr}(\mathsf{Links}).
\]
Its link prior and six class-transition formulas are
\[
\begin{array}{r@{\ :\ }l}
-0.30 & \mathsf{Links}(x,y),\\
1.15 & \mathsf{Department}(x)\land\mathsf{Links}(x,y)
        \rightarrow\mathsf{Faculty}(y),\\
0.80 & \mathsf{Department}(x)\land\mathsf{Links}(x,y)
        \rightarrow\mathsf{Staff}(y),\\
1.20 & \mathsf{Department}(x)\land\mathsf{Links}(x,y)
        \rightarrow\mathsf{Course}(y),\\
1.35 & \mathsf{Student}(x)\land\mathsf{Links}(x,y)
        \rightarrow\mathsf{Course}(y),\\
1.05 & \mathsf{Faculty}(x)\land\mathsf{Links}(x,y)
        \rightarrow\mathsf{Publication}(y),\\
0.95 & \mathsf{Project}(x)\land\mathsf{Links}(x,y)
        \rightarrow\mathsf{Publication}(y).
\end{array}
\]
The unary soft formulas are \(\theta:K_i(x)\), in the displayed class order, with
\begin{align*}
  \boldsymbol\theta={}&
  (0.13,0.17,-0.03,0.06,0.21,0.02,-0.08,-0.16).
\end{align*}


\section{Complete Experimental Results}
\label{app:experimental-results}

\subsection{Aggregation and Reproducibility}

The main benchmark comparison combines a complete two-repetition file with
disjoint one-repetition files, all from the artifact.
The full two-repetition batch and the union of the one-repetition files each cover
the same 336 domain instances and three methods, giving 1,008 method--instance rows.
Combining the files supplies three
cold measurements per successful row.
The aggregation checks case metadata,
sample counts, and equality of recorded results across the two batches.
The implementation is available at
\url{https://github.com/yuanhong-wang/WFOMC}.

For each method $M$, let $S_M$ be the set of instances for which all three
cold runs succeed, and let $t_{M,i}$ be the median of those three runtimes.
Only instances in $S_M$ are reported as solved.
For a comparison with
BP-DP (B), let $J_{M,B}=S_M\cap S_B$.
For a nonempty intersection, the
paired geometric-mean ratio is
\[
  G_{M/B}=\exp\!\left(
  \frac{1}{|J_{M,B}|}\sum_{i\in J_{M,B}}
  \log\frac{t_{M,i}}{t_{B,i}}\right).
\]
Family-level ratios restrict this intersection to the given family;
values above one favor BP-DP.
Reach is the largest tested domain size
for which all three runs succeed, rather than a limit over untested domains.

The measured interval starts after input construction and parsing and
covers the solver call, including compilation, decomposition search for
BP-DP, and evaluation.
It excludes worker startup and result serialization.
Each repetition uses a fresh runtime context.
The limits are 300 seconds
and 4\,GiB RSS.
Larger domains skipped after a resource limit are kept
separate from measured failures; Table~\ref{tab:supp-complete-status}
reports the aggregate outcomes.
For mixed outcomes, failure takes precedence over success;
categories prioritize error, memory limit, timeout, and skipped status in that order.
The five \textsc{Incremental3} errors
are recorded recursion-depth exceptions on the two-colored graph family,
not timeouts.

After applying each row's recorded correction divisor, all 223 instances
solved by at least two methods have equal recorded rational outputs.
For MLNs, the implementation converts the floating-point value of
$\exp(\theta)$ to a rational weight before exact rational computation.
The agreement therefore concerns these represented weights, not symbolic
real-valued exponential weights.
These relational benchmarks test inference on encoded structures rather than prediction on observed data.

\begin{table*}[tbp]
  \centering

  \begin{tabular}{lrrrrr}
    \toprule
    Method & Solved & TO & Mem. & Err. & Skipped \\
    \midrule
    BP-DP & 271 & 17 & 2 & 0 & 46 \\
    \fastwfomc{} & 192 & 25 & 1 & 0 & 118 \\
    \textsc{Incremental3} & 199 & 6 & 12 & 5 & 114 \\
    \bottomrule
  \end{tabular}
  \caption{Aggregate outcomes over 336 domain instances.  TO, Mem., and
  Err. denote timeout, memory limit, and other error.  Skipped denotes
  larger domains not executed after a resource limit.}
  \label{tab:supp-complete-status}
\end{table*}

\subsection{Results by Benchmark Class}

The figures and tables follow the three benchmark classes in
Appendix~\ref{app:benchmark-instances}: Sparse-Interaction Families,
Combinatorial Structures, and Relational Models.
Across all figures, solid
markers are medians of three successful cold runs.
Downward triangles and
crosses on the dashed 300-second line denote timeouts and the 4\,GiB memory
limit.

\begin{figure*}[tbp]
  \centering
  \includegraphics[width=\textwidth]{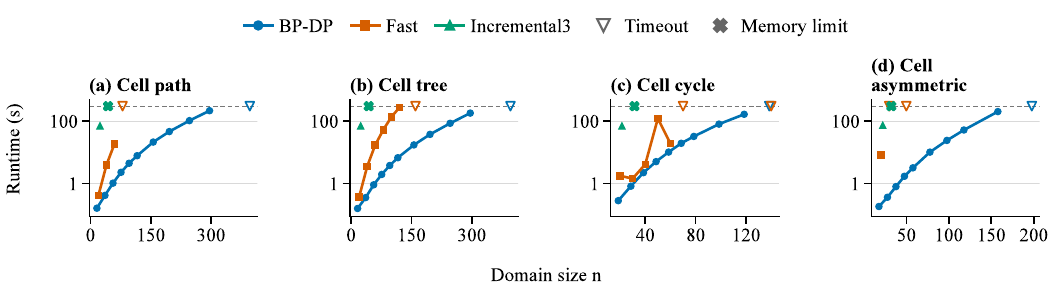}
  \caption{Runtime Comparison on Sparse-Interaction Families}
  \label{fig:supp-typed-scaling}
\end{figure*}

\begin{table*}[tbp]
  \centering

  \setlength{\tabcolsep}{5pt}
  \begin{tabular}{lrrr|rrrr}
    \toprule
    Interaction & \(q_{\mathrm H}\) & \(q_{\mathrm E}\) &
    \(d_{\mathrm H}/d_{\mathrm E}\) &
    H (s) & Exact (s) & Tail (s) & Greedy (s) \\
    \midrule
    Path       & 3 & 3 & \(2/2\) & 0.443 & 0.472 & 0.488 & 1.690 \\
    Tree       & 3 & 3 & \(2/2\) & 0.327 & 0.356 & 0.330 & 5.147 \\
    Cycle      & 4 & 4 & \(3/3\) & 2.611 & 2.190 & 2.606 & 34.068 \\
    Asymmetric & 4 & 4 & \(3/2\) & 0.893 & 0.886 & 0.833 & 292.965 \\
    \bottomrule
  \end{tabular}
  \caption{Cold BP-DP runtimes and selected-tree widths under different planner settings at $n=40$.
  Here \(q\) is JBP-width and \(d\) is BP-width.  H excludes the exact
  candidate from selection; E selects exact subset search.  Tail and Greedy
  force the tail-caterpillar and greedy candidates. Each entry is one cold
  measurement including compilation, construction of the full candidate pool,
  domain instantiation, and DP evaluation.}
  \label{tab:supp-search-ablation}
\end{table*}

For Table~\ref{tab:supp-search-ablation}, the timer surrounds
\texttt{compile\_problem} followed by \texttt{solve} in a fresh runtime context.
The first instantiation and evaluation take place inside this interval;
converting the result to a string, hashing it, and a later diagnostic
instantiation occur after the timer stops.
These are cold solver runtimes, not isolated decomposition-search times.

The recorded H runs request \texttt{heuristic-only} and select
\texttt{tail-caterpillar} on all four graphs.
Unlike the default portfolio
in Appendix~\ref{app:decomposition-search}, H excludes the exact candidate
from the selection pool.
However, the implementation constructs all
candidates before applying this filter, including the exact candidate for
$p\leq12$.
All four graphs have $p=8$, so the H timings include exact
candidate construction and are not measurements of heuristic planning
alone.
The same candidate-construction overhead is included in E, Tail,
and Greedy.
Within each family, all four recorded result hashes agree.

A separate structural check uses the explicit edge sets in
Table~\ref{tab:supp-sparse-inputs}, the stated two-step tail-caterpillar
rule, and the subset recurrence for minimum JBP-width.
For Path, Tree,
Cycle, and Asymmetric, it gives tail $(q,d)$ values
$(3,2),(3,2),(4,3),(4,3)$ and minimum $q$ values $3,3,4,4$, respectively.
Thus the tail construction attains minimum JBP-width on these four
graphs.
This structural calculation is separate from the recorded
runtime comparison.

\begin{figure*}[tbp]
  \centering
  \includegraphics[width=\textwidth]{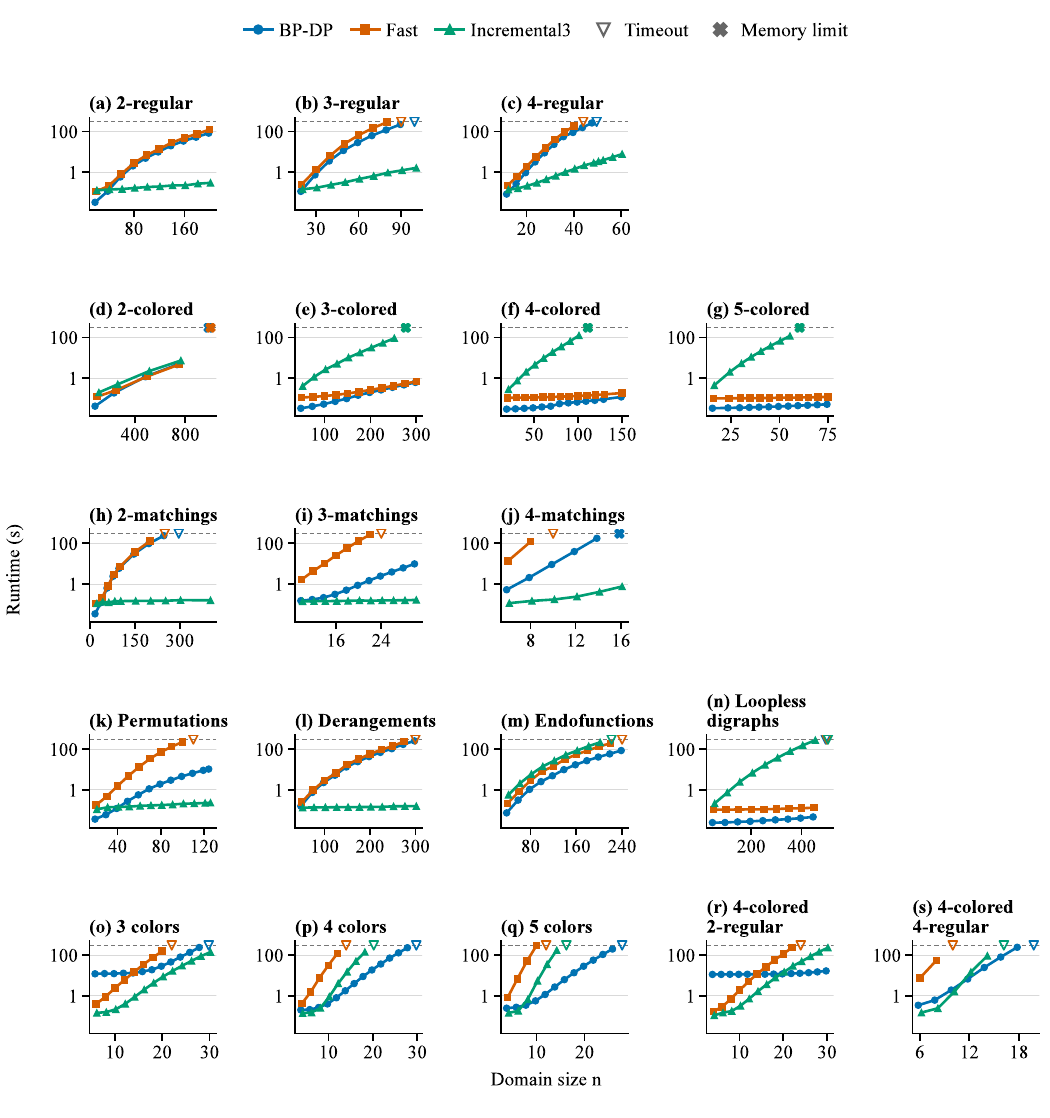}
  \caption{Runtime Comparison on Combinatorial Structures}
  \label{fig:supp-paper-core-scaling}
\end{figure*}

\begin{figure*}[tbp]
  \centering
  \includegraphics[width=\textwidth]{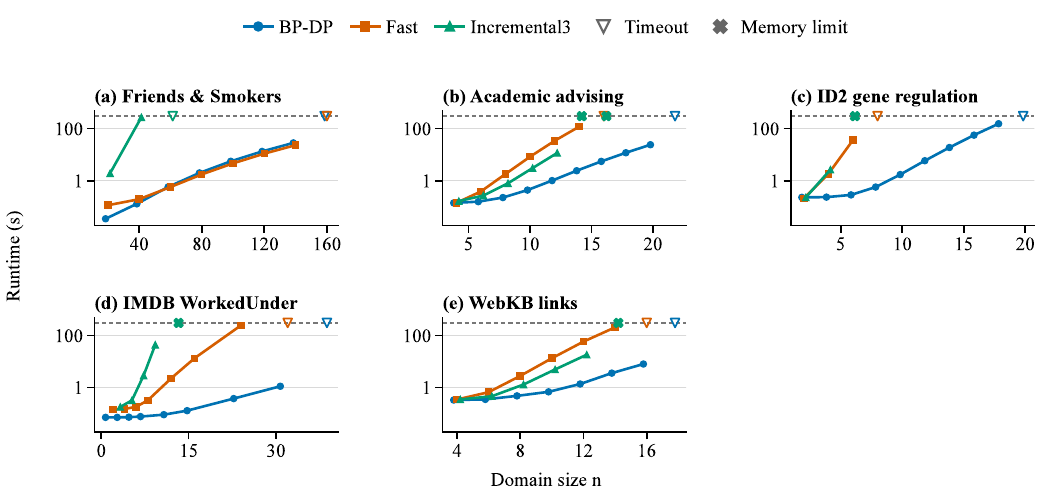}
  \caption{Runtime Comparison on Relational Models}
  \label{fig:supp-mln-scaling}
\end{figure*}

\FloatBarrier
\subsection{Family-Level Reach and Speedups}

Table~\ref{tab:supp-family-summary} reports the largest tested domain for
which all three repetitions succeed.
Its final two columns are the geometric-mean
\fastwfomc{}/BP-DP and \textsc{Incremental3}/BP-DP runtime ratios over
jointly solved domains; values above one favor BP-DP.
BP-DP reaches at least
as far as \fastwfomc{} in every family and farther in 21 of 28.
It is faster
on 175 of their 192 jointly solved instances, and the family-level ratio
favors BP-DP in 26 of 28 families.
The two exceptions are the coupled
colored-regular configurations with three colors at degree three and four
colors at degree two.

Among the 159 instances solved by all methods, BP-DP is fastest on 82,
\textsc{Incremental3} on 74, and \fastwfomc{} on three.
\textsc{Incremental3}/BP-DP has a $1.14\times$ geometric mean over $190$
joint solves, with exactly $95$ wins for each method.
The family-level
ratios favor \textsc{Incremental3} on several cardinality-enumeration
families and BP-DP on the sparse-interaction and relational families.

\begin{table*}[tbp]
  \centering

  \begin{tabular}{@{}lrrrrr@{}}
    \toprule
    Family & B & F & I & F/B & I/B \\
    \midrule
    \multicolumn{6}{l}{\itshape Sparse-Interaction Families} \\
    Cell path & 300 & 60 & 20 & 7.66 & 436.29 \\
    Cell tree & 300 & 120 & 20 & 16.02 & 443.14 \\
    Cell cycle & 120 & 60 & 20 & 3.92 & 249.67 \\
    Cell asymmetric & 160 & 20 & 20 & 44.85 & 404.41 \\
    \addlinespace
    \multicolumn{6}{l}{\itshape Combinatorial Structures} \\
    2-regular & 200 & 200 & 200 & 1.58 & 0.05 \\
    3-regular & 90 & 80 & 100 & 2.13 & 0.04 \\
    4-regular & 48 & 40 & 60 & 1.98 & 0.07 \\
    2-colored & 750 & 750 & 750 & 1.42 & 2.48 \\
    3-colored & 300 & 300 & 250 & 1.71 & 79.68 \\
    4-colored & 150 & 150 & 100 & 2.44 & 184.92 \\
    5-colored & 75 & 75 & 55 & 2.67 & 310.88 \\
    2-matchings & 250 & 200 & 400 & 1.50 & 0.04 \\
    3-matchings & 30 & 22 & 30 & 61.29 & 0.16 \\
    4-matchings & 14 & 8 & 16 & 38.51 & 0.02 \\
    Permutations & 125 & 100 & 125 & 20.00 & 0.18 \\
    Derangements & 300 & 275 & 300 & 1.35 & 0.01 \\
    Endofunctions & 240 & 220 & 200 & 3.04 & 5.71 \\
    Loopless & 450 & 450 & 450 & 3.61 & 381.20 \\
    3-col.\ 3-reg. & 28 & 20 & 30 & 0.57 & 0.10 \\
    4-col.\ 3-reg. & 28 & 12 & 18 & 21.83 & 3.14 \\
    5-col.\ 3-reg. & 26 & 10 & 14 & 49.29 & 4.92 \\
    4-col.\ 2-reg. & 30 & 22 & 30 & 0.57 & 0.37 \\
    4-col.\ 4-reg. & 18 & 8 & 14 & 43.46 & 1.04 \\
    \addlinespace
    \multicolumn{6}{l}{\itshape Relational Models} \\
    Friends--Smokers & 140 & 140 & 40 & 1.14 & 344.30 \\
    Academic & 20 & 14 & 12 & 9.26 & 3.57 \\
    ID2 & 18 & 6 & 4 & 9.74 & 3.36 \\
    IMDB & 32 & 24 & 8 & 13.37 & 22.50 \\
    WebKB & 16 & 14 & 12 & 9.06 & 3.26 \\
    \bottomrule
  \end{tabular}
  \caption{Largest robustly solved domain and paired family speedup.  B, F, and I denote BP-DP,
  \fastwfomc{}, and \textsc{Incremental3}.  F/B and I/B are conditional on
  joint termination and therefore complement, rather than replace, the reach
  columns.}
  \label{tab:supp-family-summary}
\end{table*}

\subsection{Search Cost, Topology Reuse, and Width}
\label{app:search-reuse-width}

We complement the four-graph planner comparison with analyses of search overhead,
topology reuse, and width--performance associations.

\paragraph{Search cost.}
The profiling analysis uses a single-run success criterion and includes 282 successful instances.
The main comparison requires all three cold runs to succeed and counts 271 BP-DP instances.
Across the successful profiling instances, decomposition search and DP evaluation account for
$5.53\%$ and $93.87\%$ of the summed cold runtime, respectively.
These percentages are ratios of summed stage times to summed cold runtime.

\paragraph{Topology reuse.}
In a separate evaluation of the 4-colored 2-regular family over 14 domain sizes,
reusing the decomposition topology reduces the average cost per domain from
$20.23$\,s to $2.63$\,s.
The numerical messages are rebuilt for each domain size.

\paragraph{Width and runtime.}
Across the 28 benchmark families, JBP-widths range from $q=2$ to $q=11$.
For all 14 configured cases evaluated at $n=40$, the Spearman correlation between
$q$ and runtime is $0.726$.
Across these cases, the Spearman correlation between $q$ and the paired
\fastwfomc{}/BP-DP geometric-mean speedup is $0.496$.
These associations do not establish a causal relationship.

\FloatBarrier
\section{Symmetric-Clique Compression}
\label{app:cell-compression}
For comparison with BP-DP, we spell out the compression rule of \citet{van2021faster}
using the main paper's cell notation.
A nonempty $B\subseteq[p]$ satisfies the rule if there are $w_B,s_B,q_B$ and $(t_{B,k})_{k\notin B}$ such that
\[
\begin{aligned}
 W(C_i)&=w_B,\quad r_{i,i}=s_B &&(i\in B),\\
 r_{i,j}&=q_B &&(i,j\in B,\ i\ne j),\\
 r_{i,k}&=t_{B,k} &&(i\in B,\ k\notin B).
\end{aligned}
\]
The quantifiers are separate: even when $B$ is a singleton or the whole cell set,
its local-weight and self-interaction conditions retain their meaning.
For $m$ domain elements in $B$, define
\[
J_B(m)=\sum_{\substack{\boldsymbol\zeta\in\mathbb N^B\\|\boldsymbol\zeta|=m}}
\frac{m!}{\prod_{i\in B}\zeta_i!}
\prod_{i\in B}s_B^{\binom{\zeta_i}{2}}
\prod_{\substack{i,j\in B\\i<j}}q_B^{\zeta_i\zeta_j}.
\]
The normalized contribution of this pseudo-cell is $w_B^mJ_B(m)/m!$,
and interaction with an outside cell $k$ is determined by $t_{B,k}$ and $m$.
Memoized evaluation of $J_B(0),\ldots,J_B(n)$ avoids repeating the internal sum.
BP-DP requires only the last, boundary-relative equality for a block;
heterogeneous local and internal factors remain in its exact table sum.
This generalizes the equivalence condition of this compression rule,
without implying a runtime ordering between the complete solvers.

\section{A Worked Boundary Profile Example}
\label{app:worked-example}

This example is a constructed compiled representation for explaining BP-DP,
not a benchmark instance or a claimed compilation of a particular probabilistic model.
Take four cells with local weights and interaction matrix
\[
\begin{gathered}
(W(C_i))_{i=1}^4=(1,2,3,4),\\
R=\begin{pmatrix}
2&5&2&3\\
5&7&2&3\\
2&2&11&13\\
3&3&13&17
\end{pmatrix},\\
T=((1,2),(3,4)).
\end{gathered}
\]

For $X=\{1,2\}$, the two external profiles are both $(2,3)$, so
$\BP_R(X)=\{\{1,2\}\}$ and the boundary state is $c=k_1+k_2$.
Against an outside configuration $(k_3,k_4)$, the cross-interaction factor is
\[
2^{k_1k_3}3^{k_1k_4}2^{k_2k_3}3^{k_2k_4}
=2^{ck_3}3^{ck_4}.
\]
The coefficients for different outside cells need not be equal:
the coefficient toward cell $3$ is $2$, while that toward cell $4$ is $3$.

Aggregation preserves differences inside $X$.
In particular, cells $1$ and $2$ have different local weights and different self-interactions.
The table $F_X(c)$ sums all internal configurations with total $c$.
The denominator $a!b!$ is inherited from the cell-count expression's multinomial normalization;
the global $n!$ factor is restored at the root.
Explicitly,
\[
F_X(c)=\sum_{\substack{a,b\geq0\\a+b=c}}
\frac{1^a2^b\,2^{\binom a2}7^{\binom b2}5^{ab}}{a!b!}.
\]
For $c=2$, the configurations $(2,0)$, $(1,1)$, and $(0,2)$ contribute $1$, $10$, and $14$, respectively:
\[
\begin{aligned}
F_X(2)&=\frac{1^2\cdot2}{2!}
+1\cdot2\cdot5
+\frac{2^2\cdot7}{2!}\\
&=1+10+14=25.
\end{aligned}
\]
Thus equality of the external profiles allows a single aggregate count,
while all three different internal contributions remain in the table value.

For $Y=\{3,4\}$, the profiles toward $X$ are $(2,2)$ and $(3,3)$,
so the two cells remain in distinct boundary classes.
Each leaf has one class, $X$ has one, $Y$ has two, and the root has one empty-profile class.
The displayed tree therefore has $d=\bpw(T,R)=2$ and $q=\jbpw(T,R)=3$; no optimality claim is needed.
Since $p=4$ gives direct enumeration degree $p-1=3$ as well,
this example explains exact aggregation rather than a reduction in the domain-size exponent.
Equal exponents alone do not determine actual runtimes.
The growing path family in the main paper provides the separate example of bounded width with increasing $p$.
At the root $r$, all child classes map to the single class $[4]$.
Using $X$ and $Y$ to label the corresponding child nodes, the induced state maps are
\[
\rho_{X\to r}((c))=(c),\qquad
\rho_{Y\to r}((k_3,k_4))=(k_3+k_4).
\]
Their sum is the parent state $(c+k_3+k_4)$.
Writing $F_Y(k_3,k_4)=\phi_3(k_3)\phi_4(k_4)13^{k_3k_4}$, the root recurrence is
\[
\begin{aligned}
F_r((n))={}&
\sum_{c+k_3+k_4=n}F_X(c)F_Y(k_3,k_4)\\
&\qquad{}\cdot2^{ck_3}3^{ck_4},
\end{aligned}
\]
where all counts are nonnegative and $\phi_i(k)=W(C_i)^k r_{i,i}^{\binom{k}{2}}/k!$.
Multiplication by $n!$ restores the weights of assignments to labeled domain elements.

For $n=2$, take child states $(c)=(1)$ and $(k_3,k_4)=(1,0)$, which map to parent state $(2)$.
Here $F_X(1)=1+2=3$, $F_Y(1,0)=3$, and $\Lambda_r((1),(1,0))=2$.
This state pair therefore contributes $3\cdot3\cdot2=18$ to $F_r((2))$.

As an independent finite check, direct enumeration of all $4^n$ assignments to labeled domain elements,
enumeration of all $\binom{n+3}{3}$ cell configurations,
and bottom-up evaluation of the child-state join recurrence give exactly the same totals:
\[
\begin{array}{c|rrr}
n&1&2&3\\\hline
n!F_r((n))&10&841&1{,}019{,}649
\end{array}
\]
The check uses integer and rational arithmetic with exact equality.
It validates this finite example and its normalization;
it is not an independent reproduction of the experimental solver or benchmark results.

\section{Counting Representations, Width, and Reuse}
\label{app:counting-width-reuse}

\paragraph{Histogram counting.}
LVE counting formulas summarize assignments to interchangeable ground random variables by histograms~\citep{milch2008lifted,taghipour2013lifted}.
The cell configuration $\boldsymbol\zeta$ likewise records the number of domain elements assigned to each cell.
The multinomial coefficient $n!/\prod_i\zeta_i!$ counts the labeled assignments realizing that histogram.
BP-DP further aggregates bins whose cells have identical interactions across the current decomposition boundary.
Their local weights and internal interactions may differ; these contributions are summed exactly in the subproblem table.
Thus the aggregation exploits boundary-relative equivalence in addition to the counting representation itself.

\paragraph{Width and state ranges.}
Lifted width $(w_g,w_\#)$ counts ground and counting random variables in FO-dtree clusters~\citep{taghipour2013fodtrees}.
JBP-width instead counts scalar aggregate-count coordinates in the two child boundary states of a join.
A counting variable may encode a histogram with $\binom{n+p-1}{p-1}$ values for $n$ elements and $p$ types.
Its range also affects inference complexity, so the two width notions cannot be compared by their numerical values alone.
The size of one histogram representation is not a complexity lower bound for all LVE schedules.

\paragraph{Queries and reuse across domain sizes.}
FO junction trees support repeated queries or changing evidence for a fixed model~\citep{braun2016liftedjunction}.
BP-DP does not provide the same general query interface: a query may change its compiled cells and interactions.
Both approaches can reuse their topology across domain sizes when the relevant structure is fixed.
For BP-DP, fixing the cells, interaction matrix $R$, local weights, and decomposition tree $T$
also permits numerical-table reuse in principle.
The normalized table entry for a given boundary state does not depend on the domain-size cap;
increasing that cap adds states without changing existing entries.
The current implementation reuses topology but rebuilds numerical messages, as described in Appendix~\ref{app:decomposition-search}.
The main benchmark comparison uses cold runs; the separate topology-reuse experiment is reported in Appendix~\ref{app:search-reuse-width}.

\end{document}